%% file: main.tex
\documentclass[10pt,twocolumn,letterpaper]{article}

\usepackage[pagenumbers]{cvpr} 

\usepackage{iftex}
\ifXeTeX  
  \usepackage{fontspec}
\fi

\usepackage{microtype}
\usepackage{array}
\newcommand{\best}[1]{\textbf{#1}}
\newcommand{\second}[1]{\underline{#1}}   

\newcommand{\method}{ProtWorld\xspace}
\newcommand{\mars}{MarS-FM\xspace}

\newcommand{\act}{a_{t\to t+\tau}}
\newcommand{\nullact}{\varnothing}
\newcommand{\up}{$\uparrow$}
\newcommand{\down}{$\downarrow$}

\DeclareMathOperator{\LogU}{LogU}
\renewcommand{\paragraph}[1]{\vspace{.3em}\noindent\textbf{#1}\ }  
\usepackage{algorithm}
\usepackage{algpseudocode}
\algrenewcommand\algorithmicrequire{\textbf{Input:}}
\algrenewcommand\algorithmiccomment[1]{\hfill{\color{gray}\(\triangleright\) #1}}

\definecolor{cvprblue}{rgb}{0.21,0.49,0.74}
\usepackage[pagebackref,breaklinks,colorlinks,allcolors=cvprblue]{hyperref}
\usepackage{etoc}            
\etocstandardlines
\etocstandarddisplaystyle

\def\confName{CVPR}
\def\confYear{2027}

\title{ProtWorld: An Action-Conditioned World Model of Protein Molecular Dynamics}

\author{Jeongchan Kim \quad Hongeun Kim \quad Jong Chul Ye\\
KAIST AI\\
{\tt\small \{jchan.kim, hongeun, jong.ye\}@kaist.ac.kr}}

\begin{document}
\maketitle
\etocdepthtag.toc{mainpart}

\begin{abstract}
Protein function often relies on transitions between long-lived conformations, known as \emph{metastable states}, which are costly to capture with molecular dynamics (MD) simulations that advance in femtosecond steps.
Existing generative approaches sample equilibrium conformations or emulate MD, but steering them toward a chosen state relies on a specified target structure or on external guidance.
We introduce \textbf{\method}, an action-conditioned protein dynamics \emph{world model} that predicts future structures at a specified physical time lag.
Trained solely on unlabeled MD trajectories, an \emph{action lens} maps protein structures to discrete codes that capture persistent conformational behavior and generalize to unseen proteins.
The code assigned to each future MD frame serves as a \emph{hindsight action} for training an action policy and an action-conditioned flow-matching generator.
Selecting a target code steers a protein toward that state (Task~1), while sampling codes from the learned policy produces coarse trajectories at specified physical times (Task~2).
On tetrapeptides, for target codes forecast to be rarely visited, a single call reaches the target in 47.3\% of requests versus 31.2\% for tuned classifier guidance, with substantially fewer deep atomic overlaps.
On held-out protein domains at 450\,K, trajectories spanning 500\,ns take at most five calls and agree with MD better than \mars in secondary structure and benchmark state populations, and better than chained MDGen in time-resolved unfolding.
\end{abstract}

\begin{figure*}[t]
  \centering
  \includegraphics[width=\textwidth]{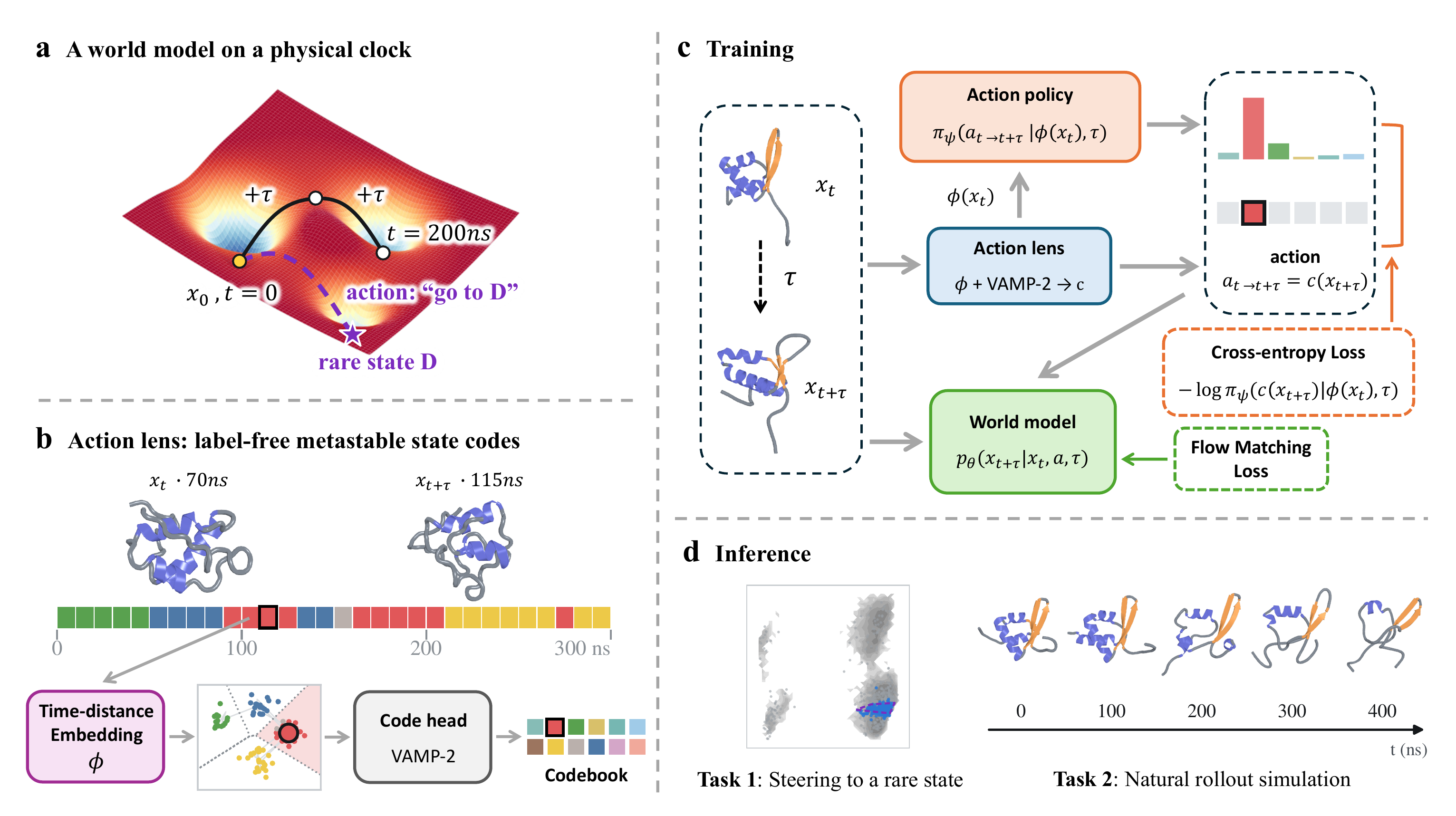}
  \caption{\textbf{\method overview.}
  \textbf{(a)}~A world model on a physical clock: each call predicts a structure at a specified physical lag $\tau$, and an action can request a target state, here a rare state D.
  \textbf{(b)}~The action lens, trained without labels: a METRA-style embedding~\cite{park2024metra} encourages short-time smoothness and separation over longer lags, and a VAMP-2 head~\cite{wu2020vamp} maps the lens features to 12 codes that retain information about later states.
  \textbf{(c)}~Training: the code of the later frame of an MD pair is the pair's \emph{hindsight action}. The world model learns to generate the later frame from the earlier one, the action and $\tau$. The action policy learns to predict the action from the earlier frame.
  \textbf{(d)}~Inference: in Task~1 the action is set to a rare state D chosen from a forecast of the codes the protein rarely visits, and in Task~2 the action policy chooses every action and the clock advances by 100\,ns per call.}
  \label{fig:overview}
\end{figure*}

\section{Introduction}
\label{sec:intro}
Protein function often depends on transitions between long-lived conformations, or \emph{metastable states}.
Molecular dynamics (MD) resolves these motions at atomic resolution, but its femtosecond integration steps make slow conformational transitions costly to simulate~\cite{shaw2010atomic,lindorff2011fast}.
Recent generative approaches seek to bridge this timescale gap: equilibrium generators sample conformational ensembles~\cite{noe2019boltzmann,jing2024alphaflow,lu2024str2str,zheng2024dig,lewis2025bioemu}, while MD emulators predict future structures and generate trajectories~\cite{klein2023timewarp,schreiner2023ito,jing2024mdgen,costa2025equijump,shen2025confrover}.
These advances motivate models of protein dynamics that generalize beyond individual systems.

A central challenge is to represent persistent conformational states consistently across proteins and predict transitions at specified physical time intervals.
Conventional Markov state models (MSM) are typically built separately for each protein from its MD trajectories, so their state labels have no shared meaning.
\mars~\cite{kapusniak2026mars} learns transitions using such protein-specific states, but neither preserves their physical duration nor exposes the destination state as an inference-time condition.
At 450\,K, where many mdCATH~\cite{mirarchi2024mdcath} domains partially unfold, the mix of states at 450\,ns overlaps that at 50\,ns by only 27\%, and on tetrapeptides~\cite{jing2024mdgen} \mars reaches a rare state that MD visits 0.25\% of the time in only 0.6\% of its samples.
We ask whether shared state codes can transfer across proteins and support both target-directed generation and time-resolved transition prediction.
Such codes should capture persistent conformations, have consistent meaning across proteins, and be assignable from individual structures without target-MD.

We introduce \emph{\method}, an action-conditioned world model (\cref{fig:overview}).
Its core is an \emph{action lens}, learned from unlabeled MD trajectories across proteins, that maps structures to shared discrete codes capturing persistent conformational behavior.
The lens assigns codes to unseen proteins without requiring their MD trajectories.
We use the code of each future frame as a \emph{hindsight action}, allowing observed MD transitions to supervise a generator conditioned on the current structure, the destination code, and the elapsed physical time.
An action specifies a desired conformational outcome rather than an external physical intervention.

For natural dynamics, an action policy predicts distribution of destination codes from the current structure and time lag.
Repeatedly sampling codes and generating future structures produces coarse trajectories with explicit physical timestamps.
Alternatively, specifying a destination code directly enables target-directed generation, including access to rarely visited states.
These components connect a transferable state representation while using the same generator.

Experiments on tetrapeptides and held-out protein domains support transfer of the learned codes.
On mdCATH, the lens improves VAMP-2 and Markov-consistency scores over the tested shared clustering baselines without fitting to target-protein MD.
On tetrapeptides, action conditioning achieves 47.3\% acceptance versus 31.2\% for tuned classifier guidance, with fewer deep atomic overlaps.
On 495 unseen mdCATH domains at 450\,K, \method generates coarse trajectories spanning 500\,ns in at most five calls each, with better agreement with MD than \mars in secondary structure and benchmark state populations.


\section{Related Work}
\label{sec:related}

\paragraph{Generative models of protein dynamics.}
Existing MD emulators learn transitions at fixed time lags~\cite{klein2023timewarp,hsu2024score} or support variable lags~\cite{schreiner2023ito,platito2026,shoghi2026starmd}.
Other approaches generate long-step transitions, trajectory segments, or ensembles~\cite{shen2025confrover,costa2025equijump,daigavane2025jamun,jing2024mdgen,dynamode2026}.
MarS-FM~\cite{kapusniak2026mars} focuses on transitions between metastable states without modeling their physical duration.
Although MDGen and Doob-based samplers support endpoint-conditioned generation~\cite{jing2024mdgen,du2024doob}, they require the target structure.
In contrast, \method conditions generation on a transferable state code and a physical time lag, without requiring a specific endpoint structure.

\paragraph{Metastable states and steering.}
TICA~\cite{perez2013tica}, VAMP and VAMPnets~\cite{wu2020vamp,mardt2018vampnets,hoffmann2022deeptime}, MSMs~\cite{prinz2011markov,husic2018markov}, SPIB~\cite{wang2021spib}, and deep generative MSMs~\cite{wu2018deep} learn slow coordinates or metastable states from system-specific MD trajectories, without shared state representations across proteins.
Enhanced sampling methods~\cite{torrie1977umbrella,laio2002metadynamics,zuckerman2017weighted} steer MD toward rare states but still require simulation, while generative models use classifier guidance~\cite{dhariwal2021diffusion} or learned conditioning~\cite{ho2022cfg}.
In contrast, our \emph{action lens} combines VAMP with a time-distance embedding~\cite{park2024metra} to learn transferable state codes from multiple proteins, which \method uses as hindsight actions for direct target-state-conditioned generation.

\paragraph{World models and latent actions.}
World models predict future states conditioned on actions~\cite{ha2018world,hafner2025dreamer,alonso2024diamond,yang2024unisim}, while LAPO, Genie, and LAPA infer latent actions encoding changes between video frames~\cite{schmidt2024lapo,bruce2024genie,ye2025lapa}.
Hindsight relabeling instead treats achieved states as goals~\cite{andrychowicz2017hindsight,ghosh2021gcsl}, while LEAP uses path actions to score trajectories~\cite{liaw2026leap}.
Unlike these approaches, \method defines actions as transferable codes of future metastable states and uses them to condition generation, enabling both target-directed transitions and time-resolved natural dynamics.

\section{Method}
\label{sec:method}

Our framework models protein dynamics through two complementary distributions.
An action policy predicts the state reached after a physical lag, and an action-conditioned generator produces a structure in that state.
Together, they approximate natural MD transitions by marginalizing over possible actions, while allowing a desired state to be specified directly for targeted generation.

\paragraph{Notation.}
The structure $x_t$ contains residue positions, orientations and torsions at physical time $t$.
The lens assigns it a state code $c_\eta(x_t)$.
An action $a$ (also written $\act$, $a_k$ or $a_D$) is the one-hot code of a destination state.
The policy $\pi_\psi$ predicts destination codes, and the world model $p_\theta(x_{t+\tau}\mid x_t,a,\tau)$ generates the structure after a physical lag $\tau$.

\subsection{Action lens: label-free state codes}
\label{sec:lens}

A good action vocabulary distinguishes the metastable states that MD leaves only rarely and ignores fast fluctuations.
We learn it from unlabeled trajectories in two stages.

\paragraph{Time-distance embedding.}
A small encoder network $\phi_\omega$ reads simple features of a structure, namely residue torsion angles and amino-acid types and, on mdCATH, collective quantities such as the radius of gyration, the helix and strand content and the share of the start structure's contacts still formed, and maps them to a 4-dimensional coordinate.
Following METRA~\cite{park2024metra}, the encoder places frames far apart in time far apart in this space, while one saved-frame interval $\Delta$ (1\,ns on mdCATH) may move a structure by at most unit distance:
\begin{equation}
\begin{aligned}
&\max_{\omega}\ \mathbb{E}_{t,\tau}\big\|\phi_\omega(x_{t+\tau})-\phi_\omega(x_t)\big\|^2\\
&\ \text{s.t.}\ \ \big\|\phi_\omega(x_{t+\Delta})-\phi_\omega(x_t)\big\|^2\le 1 .
\end{aligned}
\label{eq:metra}
\end{equation}
This objective encourages short-time smoothness while separating structures over longer lags.
Embedding distances are not calibrated transition times.

\paragraph{Code head.}
With the encoder frozen, an MLP maps $h(x)$, the concatenation of $\phi_\omega(x)$ and contextual encoder features, to probabilities $\mathbf q_\eta(x)$ over $K=12$ codes (the Appendix varies $K$).
For peptides, whose metastable conformations are largely determined by residue-level torsion states, the encoder and code head operate on individual residues and assign one code per residue, while a protein domain receives a single code.

Since metastable states persist over time, their codes should remain informative about the protein's state after a physical time lag $\tau$.
We encourage this property by maximizing the VAMP-2 score~\cite{wu2020vamp,mardt2018vampnets}, which measures the temporal correlation between the soft codes $\mathbf q_\eta(x_t)$ and $\mathbf q_\eta(x_{t+\tau})$.
Let $C_{00}$ and $C_{\tau\tau}$ denote their covariance matrices and $C_{0\tau}$ their cross-covariance, computed from MD frame pairs of the same protein.
The objective is
\begin{equation}
\begin{aligned}
\max_\eta\quad&
\mathbb E_{\mathrm{protein},\,\tau\in\mathcal T}
\left\|C_{00}^{-1/2}C_{0\tau}C_{\tau\tau}^{-1/2}\right\|_F^2\\
&+\beta H(\bar{\mathbf q}_\eta),
\end{aligned}
\label{eq:vamp}
\end{equation}
where the first term is VAMP-2 averaged over proteins and lags $\mathcal T$, $\bar{\mathbf q}_\eta$ is the batch-mean distribution and $\beta\geq0$ weights the entropy term encouraging balanced code use.
Hard codes $c_\eta(x)=\arg\max_k q_\eta(k\mid x)$ provide action labels and targets, and classifier guidance uses the soft probabilities.
Each dataset has one shared lens, applied unchanged to unseen proteins without their MD.

\subsection{Hindsight actions}
\label{sec:hindsight}
We construct training pairs $(x_t,x_{t+\tau})$ from MD trajectories, where $\tau$ is the physical time elapsed between the two structures, sampled log-uniformly to cover both fluctuations within a state and transitions between states.
Since MD contains no actions, we assign each pair a \emph{hindsight action} based on the state reached at its end, the one-hot code of the future structure:
\begin{equation}
\act=\mathrm{onehot}\big(c_\eta(x_{t+\tau})\big).
\label{eq:hindsight}
\end{equation}
For 4AA, the action concatenates the four residue-wise 12-way one-hot vectors.
This follows hindsight relabeling~\cite{andrychowicz2017hindsight}, where an achieved state is retrospectively treated as the intended goal, the current state (``stay'') for a transition within a state and the destination state otherwise.
The action provides only a state code, not the target structure, so the world model must learn to generate a future structure consistent with the requested state, the starting structure and the lag.
mdCATH training and rollouts also use an auxiliary secondary-structure (SS) condition (\cref{sec:inference}).

\subsection{Action policy}
\label{sec:prior}
For natural MD simulation, the target state is not specified in advance.
We therefore learn an \emph{action policy} $\pi_\psi$ that predicts the distribution of codes reached by MD after a time lag $\tau$.
It is a lightweight classifier that takes the lens representation $h(x_t)$, the current code $c_\eta(x_t)$ and $\tau$, trained with cross-entropy against the hindsight action:
\begin{equation}
\mathcal L_\pi=-\log\pi_\psi\big(
c_\eta(x_{t+\tau})\mid h(x_t),c_\eta(x_t),\tau\big).
\label{eq:prior}
\end{equation}
The policy plays the role of the transition matrix of a Markov state model, but it predicts from the current structure with one model shared across proteins and needs no MD of the target protein.
For short lags it typically assigns high probability to the current state, while longer lags spread probability to other states.
On mdCATH, training pairs span arbitrary starting times and lags up to 128\,ns, covering the 50--100\,ns steps of a rollout.

\subsection{World model}
\label{sec:wm}

\paragraph{Flow matching.}
We build our world model on the architecture and structural representation of \mars.
Rather than predicting absolute atomic coordinates, the model represents each residue of the future structure $x_{t+\tau}$ relative to the corresponding residue in the current structure $x_t$, using a rotation, a translation, and seven torsion angles.
This relative representation, denoted by $z_1$, is invariant to the global position and orientation of the protein.

We learn to generate $z_1$ using flow matching~\cite{lipman2023flow,albergo2023interpolants} with the interpolant $z_u=\sin(\tfrac{\pi u}{2})z_1+\cos(\tfrac{\pi u}{2})\epsilon$ between noise $\epsilon$ and $z_1$, where $u\in[0,1]$ denotes the flow time.
A velocity network $v_\theta$ learns to follow this interpolation, conditioned on the current structure $x_t$, the physical time lag $\tau$, and the action $\act$:
\begin{equation}
\mathcal L_{\mathrm{FM}}
=
\mathbb E\left[
\left\|
v_\theta(z_u,u;x_t,\tau,\act)
-
\dot z_u
\right\|^2
\right].
\label{eq:fm}
\end{equation}

\paragraph{Conditioning on lag and action.}
We extend the flow-time embedding $e_u(u)$ that conditions each \mars layer with embeddings of the physical lag $\tau$ and action $\act$:
\begin{equation}
\begin{gathered}
e(u,\tau,\act)
=
e_u(u)+e_\tau(\log\tau)+e_a(\act),\\
e_\tau(\varnothing)=0,\qquad
e_a(\nullact)=0,
\end{gathered}
\label{eq:cond}
\end{equation}
where $\varnothing$ denotes a missing lag or action.
Zero-initialized final layers in $e_\tau$ and $e_a$ preserve the pretrained \mars predictions at initialization.

We train the model with randomly dropped conditions so that it can operate in different generation modes.
When the action is omitted but the lag is given, the model learns natural MD transitions over that interval, and when the lag is omitted but the action is given, it learns to generate the requested state without specifying when it is reached.
For lag-free training, we sample frame pairs with arbitrary temporal separations and replace the lag input with $\varnothing$ with probability $p_\nullact$.

Dropping the action during training also enables classifier-free guidance~\cite{ho2022cfg}.
At a fixed lag, let $v(\act)$ and $v(\nullact)$ denote the velocity predictions with and without the action condition.
We combine them as
\begin{equation}
v_w
=
v(\nullact)
+
w\big(v(\act)-v(\nullact)\big),
\label{eq:cfg}
\end{equation}
where $w=1$ corresponds to standard action-conditioned generation, while $w>1$ strengthens the influence of the requested state.

\paragraph{Refinement.}
Two short stages then refine the generator (Appendix).
The side-chain torsion outputs are retrained with \cref{eq:fm} while the backbone network is frozen, and the generator is fine-tuned with the energy score~\cite{gneiting2007scoring}, which pulls several samples toward the MD frame while keeping them diverse.
For 4AA, a final action-conditioned flow-matching stage restores responsiveness to the requested code while keeping the backbone's structure-conditioning network frozen.

\subsection{Inference: two tasks}
\label{sec:inference}

In both tasks, sampling integrates $v_w$ (\cref{eq:cfg}) from noise with a weight $w$ set per dataset, and generated domains are relaxed (\cref{sec:setup}).

\paragraph{Task 1: Steering to a rare state.}
Following the protocol in \cref{sec:exp-task1}, we select a target code $D$ predicted to be rarely visited using only the initial structure $x_0$, without MD of the target protein, and specify it as the action $a_D=\mathrm{onehot}(D)$.
Since this task targets a state rather than a particular arrival time, we omit the physical time lag and generate the structure in a single call:
\begin{equation}
\hat x\sim p_\theta(\cdot\mid x_0,a_D,\varnothing).
\label{eq:task1}
\end{equation}

\paragraph{Task 2: Natural dynamics simulation.}
For natural dynamics, the action policy chooses the next state at every step.
Starting from $x_0$ at $t_0=0$, we repeat for $k=1,\ldots,N$:
\begin{equation}
\begin{aligned}
c_k &\sim \pi_\psi\big(\cdot\mid h(x_{t_{k-1}}),c_\eta(x_{t_{k-1}}),\tau_k\big),\\
a_k &= \mathrm{onehot}(c_k),\\
x_{t_k} &\sim p_\theta\big(\cdot\mid x_{t_{k-1}},a_k,\tau_k\big),
\qquad t_k=t_{k-1}+\tau_k .
\end{aligned}
\label{eq:task2}
\end{equation}
At each step, the sampled action specifies the next state, and the world model generates a corresponding structure after the lag $\tau_k$, which then serves as the starting point for the next step.
This autoregressive process, repeated with different actions and flow noise, produces an ensemble of coarse trajectories with explicit physical timestamps that can be compared with MD at matching times.

Autoregressive rollouts compound errors, and without conditioning each call loses slightly more secondary structure than MD (\cref{sec:exp-task2}).
A code is shared across proteins, so it cannot specify how much of a particular domain's secondary structure should remain.
On mdCATH each call therefore also receives a continuous feedback signal, the gap between the SS content forecast for its arrival time and that of the current structure.
Let $s_{\mathrm{SS}}(x)$ be the helix-and-strand fraction and $\widehat s_\xi(x_0,t)$ a regressor of $s_{\mathrm{SS}}(x_t)$ trained on start-anchored MD pairs of the training proteins.
The generator step in \cref{eq:task2} then becomes
\begin{equation}
\begin{aligned}
b_k &= \mathrm{clip}_{[-0.2,\,0.2]}\!\left[
  \widehat s_\xi(x_0,t_k)-s_{\mathrm{SS}}(x_{t_{k-1}})\right],\\
x_{t_k} &\sim p_\theta(\cdot\mid x_{t_{k-1}},a_k,b_k,\tau_k).
\end{aligned}
\label{eq:ss-condition}
\end{equation}
The value $b_k$ enters the action embedding $e_a$ together with the code and, being recomputed at every call, lets a later call correct an earlier SS error.
During training, this input is the observed SS change of the MD pair, randomly masked.
It is omitted for Task~1 and when the action is off.

With $a=\nullact$, the model generates a future structure at a given lag without the policy, which we use for the action-off rollouts and as a comparison in one-step forecasts (\cref{sec:exp-task2}).

\section{Experiments}
\label{sec:experiments}

The text reports point estimates.
\emph{Better} and \emph{worse} mean significant under a 95\% bootstrap over proteins.
Intervals, per-metric tests, training settings and evaluation details are in the Appendix.

\subsection{Setup}
\label{sec:setup}

\paragraph{Data.}
\emph{4AA}~\cite{jing2024mdgen}: tetrapeptides (four residues) simulated for 100\,ns at 350\,K in explicit water, with the same 3,109/100/100 split by sequence as MDGen.
\emph{mdCATH}~\cite{mirarchi2024mdcath}: protein domains of 50--500 residues, each with five trajectories of up to 500\,ns.
Following \mars, we use 450\,K, where many domains partially unfold within the trajectory, and its split of 4,304/538/495 domains with at most 20\% sequence identity across splits.
Generated domain structures contain atomic clashes, so each is briefly energy-minimized with its C$\alpha$ atoms restrained, a standard post-processing step for predicted structures such as the Amber relaxation of AlphaFold~\cite{jumper2021alphafold}, run with OpenMM~\cite{eastman2024openmm} ported to the GPU.
Peptides need no relaxation.
All design choices were made on development data, and we report the 4AA test-100 set and the 495 mdCATH test domains.

\paragraph{Baselines.}
On mdCATH, the main baseline is \mars with its public weights.
It samples 500 structures per domain as a two-level tree of jumps between MSM states, which have no duration.
We also run it with our relaxation, applied after sampling or inside the tree, so that relaxation is not an advantage of ours alone.
The \mars{}$\oplus$MDGen-20 hybrid~\cite{kapusniak2026mars} extends each of 50 \mars samples with a 20\,ns MDGen~\cite{jing2024mdgen} segment, which adds local motion but still no global clock.
We train MDGen-20 ourselves on the same training split and also chain it from the start over 25 calls, giving a 475\,ns trajectory.
PLaTITO~\cite{platito2026} also takes a physical lag, but its public weights were trained on the MD of 422 of the 495 test domains, so it is not in the tables.
For Task~1, \mars has no target input, so we steer it toward the same target with classifier guidance from our lens.

\begin{figure*}[t]
  \centering
  \includegraphics[width=\textwidth]{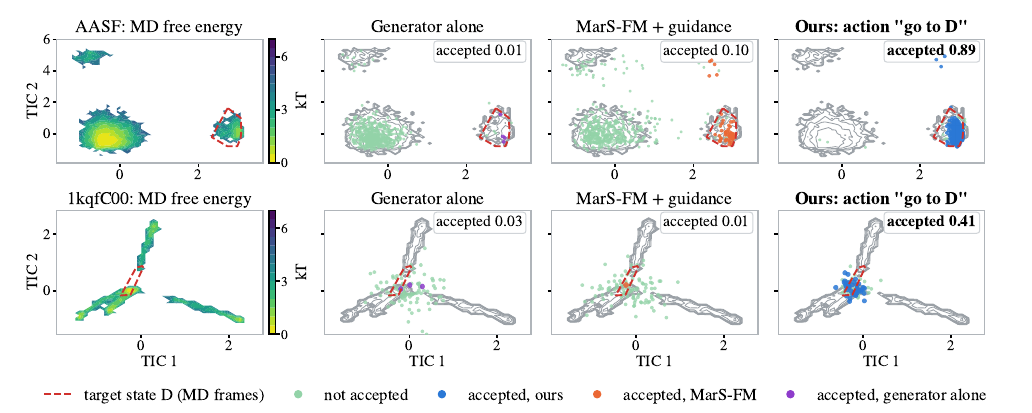}
  \caption{\textbf{Task 1 examples, one call per request}. Requests for a rare state $D$ (red dashed: its MD frames) from a 4AA (top) and mdCATH (bottom), shown on the two slowest MD coordinates (TICA). Colored points are draws the judge accepts. In these examples, draws with the action land in $D$ far more often than those of the generator alone or of guided \mars.}
  \label{fig:task1}
\end{figure*}

\subsection{Action lens and action policy}
\label{sec:exp-lens}

\paragraph{The action lens captures persistent states.}
For an unseen protein, the lens should name states that MD keeps for a long time, so we score each state definition on held-out MD of the test proteins in two ways.
\emph{VAMP-2} (\cref{sec:lens}) measures how well a structure's state predicts its state one lag later.
\emph{Markov} consistency, the Chapman--Kolmogorov test of Markov state models, measures how well the transition matrix at one lag, applied repeatedly, reproduces the transitions observed at a longer lag.
\emph{Zero-shot} definitions use no MD of the test protein.
Besides the lens, they include $k$-means and TICA $\to$ $k$-means~\cite{perez2013tica} clusterings fit on the training proteins.
These clusterings use slow quantities chosen by hand that the lens also reads, namely radius of gyration, SS content and native contacts on mdCATH and torsions on 4AA.
As references that need the protein's MD first, we also score the same clusterings refit on that MD and the 10 per-protein states on which \mars is trained.

\begin{table}[t]
\centering
\footnotesize
\setlength{\tabcolsep}{2.6pt}
\begin{tabular}{@{}lcccc@{}}
\toprule
& \multicolumn{2}{c}{4AA} & \multicolumn{2}{c}{mdCATH} \\
\cmidrule(lr){2-3}\cmidrule(l){4-5}
State definition & VAMP-2\up & Markov\up & VAMP-2\up & Markov\up \\
\midrule
\multicolumn{5}{@{}l}{\emph{Zero-shot: no MD of the test protein}} \\
\quad\textbf{Lens (ours)} & \textbf{4.19} & \textbf{.072} & \textbf{1.00} & \textbf{.68} \\
\quad $k$-means & 2.48 & .062 & .47 & .66 \\
\quad TICA $\to$ $k$-means & 1.31 & .044 & .34 & .63 \\
\midrule
\multicolumn{5}{@{}l}{\emph{Built from the test protein's own MD}} \\
\quad\mars states$^\dagger$ & 1.17 & .210 & .56 & .47 \\
\quad $k$-means & 2.62 & .051 & 1.04 & .56 \\
\quad TICA $\to$ $k$-means & 2.25 & .063 & 1.01 & .55 \\
\bottomrule
\end{tabular}
\caption{\textbf{State definitions scored on held-out MD} of the test proteins (medians; higher is better). Markov: Chapman--Kolmogorov consistency. Bold: best without MD of the test protein. $^\dagger$Per peptide. Other 4AA definitions are per residue, so scores are not directly comparable. Without the protein's MD, the lens predicts MD's later state best.}
\label{tab:lens}
\end{table}

On mdCATH, the lens scores 2$\times$ the VAMP-2 of the zero-shot clusterings without any MD of the test protein, although those clusterings use the same slow quantities (\cref{tab:lens}).
The lens also scores 1.8$\times$ the \mars states and about as high as the clusterings refit on the protein's own MD.
On 4AA, the lens has the highest VAMP-2 among residue-level definitions, including clusterings refit on the peptide's own MD.
Most of this lead is on VAMP-2, the score the lens is trained on.
On Markov consistency, which it is not trained on, the lens is still the best zero-shot definition on both datasets, but by a smaller margin.
The per-peptide \mars states have higher Markov consistency on 4AA, but use a different state granularity.

\begin{table}[t]
\centering
\footnotesize
\setlength{\tabcolsep}{2.6pt}
\begin{tabular}{@{}lcccc@{}}
\toprule
 & \multicolumn{2}{c}{$\tau=50$\,ns} & \multicolumn{2}{c}{$\tau=100$\,ns} \\
\cmidrule(lr){2-3}\cmidrule(l){4-5}
Predictor & Perpl.\down & Top-1\up & Perpl.\down & Top-1\up \\
\midrule
\multicolumn{5}{@{}l}{\emph{Zero-shot: no MD of the test protein}} \\
\quad\textbf{Action policy (ours)} & \textbf{3.10} & \textbf{.58} & \textbf{3.62} & \textbf{.53} \\
\quad Transitions, training MD & 3.74 & .53 & 4.35 & .47 \\
\midrule
\multicolumn{5}{@{}l}{\emph{Built from the test protein's own MD}} \\
\quad Transitions, own MD & 3.23 & .58 & 3.75 & .55 \\
\bottomrule
\end{tabular}
\caption{\textbf{The action policy as a forecaster} of the lens code MD reaches $\tau$ later (mdCATH). Perpl.: perplexity (12 for a uniform guess); Top-1: accuracy of the top code. Transitions: code-to-code transition matrices counted on MD, as in an MSM. Bold: best without MD of the test protein. The policy beats the matrix from training MD and matches the one from the protein's own MD.}
\label{tab:policy}
\end{table}

\paragraph{The action policy predicts where MD goes.}
On mdCATH, we predict future codes 50 or 100\,ns after MD frames sampled every 10\,ns.
The policy beats transition matrices pooled over training proteins and matches matrices fitted on each test protein's other four replicas (\cref{tab:policy}).
It overestimates persistence at the folded start: the predicted 50\,ns stay probability is .45 versus .17 in MD.
For sources at 50--350\,ns, the aggregate 50\,ns stay-probability error is within .04.

\subsection{Task 1: steering to a rare state}
\label{sec:exp-task1}

\paragraph{Rare targets.}
A forecaster similar to the action policy, trained separately on training-protein MD (Appendix), predicts from the initial structure and sequence alone how often the protein will visit each code.
The target $D$ is the non-start code whose predicted occupancy is closest to 0.25\% on 4AA or 2\% on mdCATH.
Target-protein MD is used only for evaluation, where eligible targets have median observed occupancies of about 0.25\% on 4AA and 1.5\% on mdCATH.

\paragraph{One call, one tool, independent judge.}
Each request gets one call, in which our generator uses only the action and \mars only lens guidance toward the same target.
A structure is accepted if it has no clash and a \emph{judge}, a second lens trained with another seed and never used for requests or guidance, reads $D$.
A protein is scored only if its MD contains $D$ often enough and the judge recognizes $D$ in those frames, a rule fixed before any request.
Because requests, guidance and the judge all rely on lenses, two further scores apply no lens to generated structures.
\emph{MD-neighbor acceptance} accepts a structure only if its nearest MD frame belongs to $D$ and it has no clash.
\emph{Structural success} also requires that frame to lie within a distance cutoff set from MD alone, the distance within which 95\% of the target's MD frames find a target frame from another visit (4AA) or replica (mdCATH).
Both apply the same rule to every method.
Targets remain lens-defined, and whether the codes themselves are persistent states is tested separately on held-out MD (\cref{tab:lens}).

\begin{table}[t]
\centering
\footnotesize
\setlength{\tabcolsep}{1.4pt}
\begin{tabular}{@{}lcccccccc@{}}
\toprule
 & \multicolumn{4}{c}{4AA} & \multicolumn{4}{c}{mdCATH} \\
\cmidrule(lr){2-5}\cmidrule(l){6-9}
 & Acc.\up & MD\up & Str.\up & Ovl.\down & Acc.\up & MD\up & Str.\up & Ovl.\down \\
\midrule
\textbf{Ours, action} & \textbf{.473} & \textbf{.340} & \textbf{.324} & \textbf{.024} & \textbf{.146} & \textbf{.044} & \textbf{.040} & \textbf{.043} \\
Ours + guidance & .171 & .130 & .112 & .118 & .098 & .036 & .020 & .065 \\
\mars + guidance & .139 & .106 & .091 & .114 & .108 & .033 & .017 & .096 \\
\midrule
Ours, no action & .008 & .005 & .004 & .028 & .091 & .035 & .020 & .065 \\
\mars & .006 & .004 & .003 & .056 & .108 & .033 & .018 & .097 \\
\bottomrule
\end{tabular}
\caption{\textbf{Task 1 on the test sets}, one call per request. Acc.: judge acceptance; MD: MD-neighbor acceptance; Str.: structural success with the MD-calibrated 95th-percentile distance cutoff; Ovl.: share with a deep van der Waals clash (4AA) or overlapping C$\alpha$ atoms after relaxation (mdCATH). Targets are lens-defined. All columns use 173 targets on 4AA. \emph{No action}: our generator with the action off; \mars: unguided. The action improves structural success over guided \mars on both datasets. Tuned-guidance results are in the Appendix.}
\label{tab:task1}
\end{table}

\paragraph{4AA.}
To test more than one state per peptide, the three combinations whose shares are closest to 0.25\% become three targets, and 173 of the 300 peptide--target pairs qualify, each with 512 independent one-call requests.
With one call, the action reaches the requested state in nearly half of the requests, 3.4$\times$ as often as guided \mars, on each of the three targets and on 164 of the 173 pairs (\cref{tab:task1}, \cref{fig:task1}).
Without the action or guidance, both generators almost never reach it, so the action raises the rate about 60$\times$.
The lead also holds under MD-neighbor acceptance and structural success.
Guidance applied to our own generator does about as well as guidance on \mars, so the gain comes from the action, not from a better generator.
Action structures have 5$\times$ fewer deep atomic overlaps than guided sampling.
With guidance strength and schedule tuned on development peptides, guided \mars reaches .312 on test, below the action's .473, with 11$\times$ the action's deep overlaps and a structural success of .218 against .324.

\begin{table*}[!t]
\centering
\footnotesize
\setlength{\tabcolsep}{4.2pt}
\begin{tabular}{@{}lcccccccccc@{}}
\toprule
 & Diversity & Global & Per-target & RMSF & $R_g$ & SS & MSM & $\Delta G$ & $\Delta G$ & CA \\
 & $r$ \up & RMSF $r$ \up & RMSF $r$ \up & JSD \down & JSD \down & JSD \down & JSD \down & MAE \down & $r$ \up & overlap \down \\
\midrule
\textcolor{gray}{MD (oracle)} & \textcolor{gray}{.822} & \textcolor{gray}{.825} & \textcolor{gray}{.896} & \textcolor{gray}{.185} & \textcolor{gray}{.073} & \textcolor{gray}{.072} & \textcolor{gray}{.192} & \textcolor{gray}{0.892} & \textcolor{gray}{.896} & \textcolor{gray}{.000} \\
\midrule
\mars & \underline{.656} & \textbf{.715} & .887 & \underline{.257} & .100 & .132 & .189 & 1.064 & .858 & .899 \\
\mars + R & .653 & \underline{.712} & .887 & \textbf{.254} & \underline{.088} & .142 & .181 & 1.174 & \underline{.861} & .102 \\
Hybrid + R & .634 & .694 & .834 & .330 & .108 & \textbf{.121} & .235 & \textbf{1.034} & \underline{.861} & .095 \\
MDGen-20 chain & .300 & .341 & .411 & .506 & .207 & .257 & .441 & 1.370 & .821 & .859 \\
\midrule
\method, action off & .605 & .650 & \underline{.892} & .271 & \textbf{.081} & .150 & \textbf{.155} & 1.290 & \textbf{.871} & \underline{.092} \\
\textbf{\method} & \textbf{.677} & .704 & \textbf{.895} & .271 & \underline{.088} & \underline{.123} & \underline{.158} & \underline{1.053} & .843 & \textbf{.066} \\
\bottomrule
\end{tabular}
\caption{\textbf{Task 2 on mdCATH test: the official \mars benchmark.} $r$: correlation with MD; JSD: Jensen--Shannon divergence from MD; Diversity: pairwise RMSD; R: relaxation inside the sampling loop; Hybrid: \mars{}$\oplus$MDGen-20. Bold: best; underlined: second best (MD excluded). Gray: one MD trajectory scored against the other four, a reference that many-chain ensembles can beat on MSM JSD. \method improves on \mars{}+R in SS, MSM and $\Delta G$ error.}
\label{tab:task2}
\end{table*}

\paragraph{mdCATH.}
On mdCATH one code summarizes a whole domain, and at 450\,K many domains pass through several codes as they partially unfold.
Both generators already reach the target in about 10\% of calls without any conditioning, against under 1\% on 4AA, which leaves less room for steering, and MD itself never reaches the target in a quarter of the trajectories.
We use 60 of the 358 qualifying domains, drawn at random, with 100 requests each.
One call with the action reaches the target 1.6$\times$ as often as the same generator without it, and more often than guidance on our generator.
Against guided \mars the action is on par (higher on 36 domains, lower on 22).
MD-neighbor acceptance is similar across methods, but structural success favors the action over guided \mars (.040 vs .017).
The structural results on both datasets hold at the 90th and 99th percentiles.

\subsection{Task 2: natural simulation on a physical clock}
\label{sec:exp-task2}

\paragraph{Ensemble agreement with MD.}
Rollouts advance 100\,ns per call.
Two groups of 50 trajectories, whose first steps are 50 and 100\,ns, give 50 frames at every 50\,ns up to 500\,ns, with five calls per trajectory and 500 frames per domain.
On mdCATH, ``with the action'' means the code and the SS condition (\cref{eq:ss-condition}) together, and the Appendix ablates the two separately.
We score this ensemble with the nine official \mars metrics and the share of frames with overlapping C$\alpha$ atoms (\cref{tab:task2}).
The metrics cover ensemble diversity, per-residue flexibility (RMSF), size ($R_g$), SS, benchmark MSM states and a population-based folding free-energy proxy $\Delta G$, which on these unfolding trajectories is not an equilibrium free energy.

\method is closer to MD than \mars with the same relaxation on SS, MSM states and $\Delta G$ error, and no metric is significantly worse, although its flexibility scores and $\Delta G$ correlation are slightly lower.
On the other 73 test domains, \method rollouts are closer to MD than PLaTITO on five of the seven official metrics computable from C$\alpha$ atoms alone and worse on none.
They also follow MD's unfolding over time more closely, with a still-native fraction error of .060 against .236 (Appendix).
Hybrid+R, which extends \mars samples with MDGen-20 segments, has the lowest SS and $\Delta G$ errors.
The action improves diversity, flexibility, SS and $\Delta G$ error over the same model without it, at slightly worse $R_g$ JSD and $\Delta G$ correlation.
Generating the 500-frame ensemble of a 104-residue domain takes about 10 GPU-minutes, comparable to \mars with the same relaxation, against about 10 GPU-hours for a single 500\,ns MD trajectory.

\begin{figure}[t]
  \centering
  \includegraphics[width=\columnwidth]{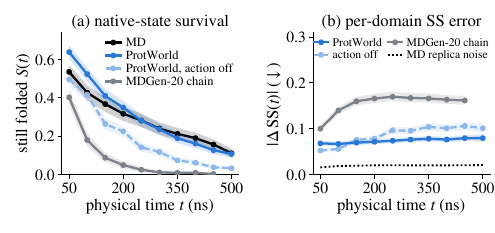}
  \caption{\textbf{Time-resolved agreement on mdCATH test.} Rollouts vs MD at the same time $t$: (a)~fraction of trajectories still native; (b)~per-domain error of the helix-and-strand fraction (dotted: MD replica noise). Bands: 95\% CI over domains. Action conditioning improves agreement with MD's unfolding over 500\,ns and reduces the growth of SS error.}
  \label{fig:clock}
\end{figure}

\paragraph{Comparing with MD at the same time.}
Every \method frame carries a time stamp and is compared with MD at the same time (\cref{fig:clock}, \cref{tab:clock}).
\mars samples carry none, so only models with a clock enter this comparison.
A trajectory counts as still native while its native contacts stay above the domain's MD threshold at all sampled times up to $t$.
The fraction of trajectories still folded follows MD over 500\,ns.
Over the first 150\,ns it lags MD by about 50\,ns, because the action policy overestimates how long a domain stays in its starting state (\cref{sec:exp-lens}), and from about 250\,ns on the two agree.
Without the action, domains unfold too fast, and most MDGen-20 chains have unfolded by 100\,ns.
The probability of unfolding within the next 100\,ns is nearly as close to MD as one MD trajectory is to the others.
Per-domain errors in native contacts and SS barely drift over 500\,ns, whereas they grow without the action and along MDGen-20 chains, and domains unfold in an order closer to MD's than with MDGen-20.
The late start shows in the C$\alpha$-RMSD to the start, better tracked without the action.
Compared with zero-shot $k$-means actions, learned codes improve $R_g$ JSD (.088 vs .108) and reduce C$\alpha$ overlaps, while $S(t)$ errors are similar (.037 vs .038, Appendix).

\begin{table}[t]
\centering
\footnotesize
\setlength{\tabcolsep}{2.0pt}
\begin{tabular}{@{}lcccccc@{}}
\toprule
 & $S(t)$ & Unfold & RMSD & Order & \multicolumn{2}{c}{Drift \down} \\
\cmidrule(l){6-7}
 & err.\,\down & err.\,\down & err.\,\down & $\rho$\,\up & $Q$ & SS \\
\midrule
\textcolor{gray}{MD (replica)} & \textcolor{gray}{.016} & \textcolor{gray}{.203} & \textcolor{gray}{2.32} & \textcolor{gray}{.73} & \textcolor{gray}{--} & \textcolor{gray}{--} \\
MDGen-20 & .217 & .541 & 8.41 & .45 & $+$.051 & $+$.042 \\
\method, action off & .097 & .241 & \textbf{2.58} & .54 & $+$.037 & $+$.051 \\
\textbf{\method} & \textbf{.037} & \textbf{.216} & 3.04 & \textbf{.56} & $\mathbf{-.008}$ & $\mathbf{+.013}$ \\
\bottomrule
\end{tabular}
\caption{\textbf{Agreement with MD at the same time} (mdCATH test; models with a clock). err.: error against MD, per domain except for $S(t)$, where it is the gap between the still-native curves over 50--500\,ns; $S(t)$: still-native fraction (\cref{fig:clock}a); Unfold: unfolding within the next 100\,ns; RMSD: C$\alpha$-RMSD to the start (\AA); Order: rank correlation of the unfolding order with MD; Drift: change of the native-contact ($Q$) and SS errors over 500\,ns. Gray: one MD trajectory against the other four.}
\label{tab:clock}
\end{table}

\begin{figure}[t]
  \centering
  \includegraphics[width=\columnwidth]{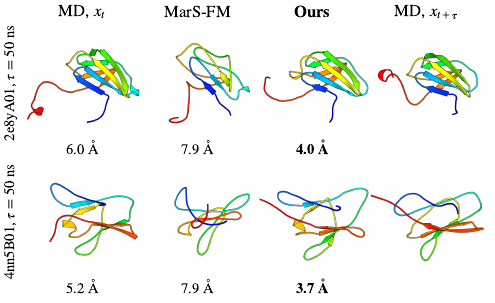}
  \caption{\textbf{Forecasting from an MD frame} (mdCATH). From $x_t$, \method (one call, action drawn from the policy) and \mars each draw four samples. Shown is the draw closest to the MD frame $x_{t+\tau}$, with its C$\alpha$-RMSD to $x_{t+\tau}$ (under $x_t$: the MD change). Top: the C-terminal tail moves while the $\beta$-sheet is kept, which the closest \mars draw partly loses. Bottom: loops of a partly unfolded domain rearrange.}
  \label{fig:forecast}
\end{figure}

\paragraph{Forecasting from any MD state.}
From an MD frame, one call of \method with an action drawn from the policy forecasts the structure 50\,ns later, the horizon fixed in advance (\cref{fig:forecast}).
We score four draws per frame with the CRPS, a standard score for probabilistic forecasts.
From frames at 100, 200 and 300\,ns of 476 test domains, the CRPS is .048 against .067 for \mars jumps on native contacts and .051 against .068 on SS content, and the draws hit the judge state in .47 of cases against .36.
Without the action, the forecasts are as good on native contacts and slightly worse on SS content and the judge state.

\paragraph{One call or two.}
A simulator should reach the same states at a given time whether it gets there in one long step or in two short ones.
From MD frames of the test domains, we therefore compare one 100\,ns call with two 50\,ns calls (Appendix).
Without the action, two calls unfold a domain further than one, leaving 29\% of the native contacts after 100\,ns against 33\% after one call and 36\% in MD.
With the action, both routes keep 33\%, against 36\% in MD.
We also run a Chapman--Kolmogorov test against MD itself in the lens codes, asking how well the 50\,ns transitions, applied twice, predict the 100\,ns transitions (1 is perfect).
This score is .77 to .78 in MD, .67 for the generator alone and .72 with the action.

\paragraph{4AA.}
On 4AA test-100, \method rollouts (2\,ns per call) are closer to MD than \mars rollouts on all four slow-coordinate ensemble metrics, at a higher backbone-torsion divergence.
Their 2\,ns transitions between states are closer to MD than two halves of the same MD are to each other (JSD .23 vs .39).
At the evaluated 2\,ns lag, action conditioning gives no measurable rollout improvement on 4AA, although it enables steering in Task~1.

\section{Conclusion}
\label{sec:conclusion}

\method casts protein MD as a world model with a learned action space.
The action lens assigns shared state codes to unseen proteins, hindsight labeling turns MD pairs into labeled transitions, and a physical lag specifies the time of each rollout prediction.
Action conditioning improves peptide judge acceptance over tuned guidance, reduces overlaps, and improves the distance-calibrated structural success rate on both datasets.
Policy-driven rollouts improve time-resolved unfolding agreement and are closer to MD than \mars in secondary structure and benchmark state populations.
Learned action vocabularies could make other molecular simulators steerable where the meaningful states are unknown.

\paragraph{Limitations.}
Our data cover peptides at 350\,K for 100\,ns and protein domains at 450\,K for 500\,ns, where partial unfolding dominates the slow motion of many domains, so physiological temperatures and microsecond folding or binding are untested.
Each dataset has its own lens.
On mdCATH, judge acceptance and nearest-neighbor acceptance alone do not distinguish the action from guided \mars.
The distance-calibrated structural check favors the action, but its absolute success rate is only 4\% on 56 domains.
Targets remain lens-defined, so this check does not establish control of arbitrary metastable basins.
Rollouts leave the folded start about 50\,ns late, and global flexibility trails \mars.
On peptides, backbone torsions trail \mars and the slowest relaxation is about 30\% too fast.

\newpage
\section*{LLM Usage Statement}
We used LLM-based tools (ChatGPT, Claude) in five areas: writing and editing text, related work and citations, code and implementation, experiments (design, execution and analysis of results), and figures, diagrams and visual material.

{
\small
\bibliographystyle{ieeenat_fullname}
\bibliography{main}
}

\clearpage
\onecolumn
\appendix
\etocdepthtag.toc{supppart}

\begin{center}
  {\Large\textbf{\thetitle}}\\[.5em]
  {\large Supplementary Material}
\end{center}

\etocsettagdepth{mainpart}{none}
\etocsettagdepth{supppart}{subsection}
\input{supp_body}   

\end{document}

%% file: supp_body.tex
\noindent
This supplement gives the implementation details of every trained component (\cref{sec:impl}), extended results for the action lens and the action policy (\cref{sec:lens-app}), Task~1 (\cref{sec:task1-app}) and Task~2 (\cref{sec:task2-app}).
Tables and figures continue the numbering of the main paper.
Unless stated otherwise, intervals are 95\% bootstrap intervals over proteins, and \emph{better} or \emph{worse} means that the interval of the paired difference excludes zero.
In every table, \best{bold} marks the best and \second{underline} the second-best value among the models, excluding MD.
n/a marks scores that do not apply.

{\small\tableofcontents}

\clearpage
\section{Implementation details}
\label{sec:impl}

\subsection{Notation}
\label{sec:notation}

\Cref{tab:notation} collects the symbols and abbreviations used in the main paper and in this supplement.

\begin{table}[h]
\centering
\footnotesize
\setlength{\tabcolsep}{6pt}
\renewcommand{\arraystretch}{1.06}
\begin{tabular}{@{}>{\raggedright}p{3.6cm}>{\raggedright\arraybackslash}p{12.2cm}@{}}
\toprule
Symbol & Meaning \\
\midrule
\multicolumn{2}{@{}l}{\emph{Structures and time}} \\
$x_t$, $x_0$ & structure at physical time $t$; start structure of a trajectory \\
$t$, $\tau$ & time in a trajectory; physical lag of one generation call \\
$\nullact$ & a missing lag or a missing action \\
$\LogU[a,b]$ & log-uniform distribution on $[a,b]$ \\
$Q$, $Q^\ast$ & fraction of the start structure's native contacts that a structure keeps (\cref{eq:q}); the domain's still-native threshold \\
$R_g$, SS, $s_{\mathrm{SS}}(x)$ & radius of gyration; secondary structure; helix-and-strand fraction of $x$ \\
\midrule
\multicolumn{2}{@{}l}{\emph{Action lens} (\cref{sec:lens})} \\
$\phi_\omega$ & time-distance encoder of \cref{eq:metra} \\
$\Delta$ & time step over which a structure may move by at most unit distance in \cref{eq:metra} \\
$\lambda$ & Lagrange multiplier of that constraint \\
$h(x)$ & lens representation: the embedding $\phi_\omega(x)$ with the encoder's other features \\
$\mathbf q_\eta(x)$, $c_\eta(x)$ & soft code probabilities; hard code, the most probable code \\
$K$, $\mathcal T$, $\beta$ & number of codes (12); lags of the VAMP-2 objective; weight of the entropy term (\cref{eq:vamp}) \\
\midrule
\multicolumn{2}{@{}l}{\emph{Actions and policy} (\cref{sec:hindsight,sec:prior,sec:inference})} \\
$a$, $D$ & action, the one-hot code of a destination state; target code of a Task~1 request \\
$\pi_\psi$ & action policy \\
$\widehat s_\xi(x_0,t)$ & SS regressor, the helix-and-strand fraction forecast for time $t$ \\
$b$ & SS condition of the mdCATH action, the clipped gap between $\widehat s_\xi$ and the current $s_{\mathrm{SS}}$ (\cref{eq:ss-condition}) \\
\midrule
\multicolumn{2}{@{}l}{\emph{World model} (\cref{sec:wm})} \\
$u$ & flow time, from 0 (noise) to 1 (generated structure) \\
$v_\theta$ & velocity network \\
$e_u$, $e_\tau$, $e_a$ & embeddings of flow time, lag and action (\cref{eq:cond}) \\
$p_\nullact$ & share of training pairs whose lag is replaced by $\nullact$ \\
$w$ & classifier-free guidance weight of the action (\cref{eq:cfg}); $w=1$ is plain conditioning \\
$S$ & samples drawn per training pair in the energy score (\cref{eq:es}) \\
\midrule
\multicolumn{2}{@{}l}{\emph{Classifier guidance of the baselines} (\cref{sec:baselines})} \\
$s$ & guidance strength, the factor on the gradient of the lens log-probability of $D$ \\
$\hat x_1$ & clean structure predicted from the current sample at flow time $u$ \\
$[u_{\min},u_{\max}]$ & flow-time window in which guidance acts \\
$c$ & norm to which the guidance gradient of each residue is clipped \\
Hard / smooth gradients & contact counts with hard distance cutoffs, or with each cutoff replaced by a sigmoid of width 0.5\,\AA\ in the backward pass \\
\midrule
\multicolumn{2}{@{}l}{\emph{Relaxation} (\cref{sec:relax})} \\
$\mathcal R$, $\kappa$ & C$\alpha$-restrained energy minimization (\cref{eq:relax}); strength of the C$\alpha$ restraint \\
\midrule
\multicolumn{2}{@{}l}{\emph{Abbreviations in result tables}} \\
Acc. & judge acceptance: the judge reads $D$ and the structure has no clash (4AA) or C$\alpha$ overlap (mdCATH) (\cref{eq:task1-metrics}) \\
MD & MD-neighbor acceptance: the nearest MD frame belongs to $D$, with the same structural filter \\
Str.$_q$ & structural success with the distance cutoff at the $q$-th percentile of MD (\cref{sec:targets}) \\
Ovl. & share of structures with a deep van der Waals clash (4AA) or overlapping C$\alpha$ atoms after relaxation (mdCATH) \\
$S(t)$ & still-native fraction at time $t$ (\cref{eq:surv}) \\
err. & error against MD; for $S(t)$, the mean gap between the curves over 50--500\,ns \\
CRPS & continuous ranked probability score of a forecast from four draws (\cref{eq:crps}) \\
Perpl., Top-1 & perplexity and top-1 accuracy of a code forecast \\
+R & with our relaxation inside the sampling loop (\cref{sec:relax}) \\
Hybrid & \mars{}$\oplus$MDGen-20 of the \mars paper (\cref{sec:baselines}) \\
\up, \down & higher is better, lower is better \\
\bottomrule
\end{tabular}
\caption{\textbf{Notation.} Equation numbers below 11 refer to the main paper.}
\label{tab:notation}
\end{table}

\subsection{Data}
\label{sec:data}

\Cref{tab:data} summarizes the two datasets.
We use the splits of MDGen for 4AA and of \mars for mdCATH, so no test protein is seen during training of any of our components.
For every component, all choices were made on the training and development proteins.

\begin{table}[h]
\centering
\footnotesize
\setlength{\tabcolsep}{5pt}
\begin{tabular}{@{}lll@{}}
\toprule
 & 4AA (tetrapeptides) & mdCATH (protein domains) \\
\midrule
Residues & 4 & 50--500 \\
Temperature & 350\,K & 450\,K \\
Trajectories per protein & 1 $\times$ 100\,ns & 5 $\times$ up to 500\,ns \\
Frame interval used & 10\,ps & 1\,ns \\
Split (train / development / test) & 3,109 / 100 / 100 peptides & 4,304 / 538 / 495 domains, $\le$20\% sequence identity across splits \\
State code & one per residue (12$^4$ combinations) & one per domain (12 codes) \\
Action & four residue one-hot codes & one-hot code + SS condition (\cref{eq:ss-condition}) \\
Lag per call & 10\,ps--4\,ns (rollouts: 2\,ns) & 1--128\,ns (rollouts: 100\,ns) \\
Relaxation of generated structures & none & C$\alpha$-restrained minimization (\cref{sec:relax}) \\
\bottomrule
\end{tabular}
\caption{\textbf{Datasets and system-specific settings.} The world model, its losses and the inference procedure are shared. The lens, the policy and the content of the action are set per dataset (\cref{tab:lens-hp,tab:policy-hp}).}
\label{tab:data}
\end{table}

\subsection{Action lens}
\label{sec:lens-impl}

The lens is trained in two stages (\cref{sec:lens}), with the settings in \cref{tab:lens-hp}.
We solve \cref{eq:metra} as in METRA, with a Lagrange multiplier that grows whenever one step $\Delta$ moves a structure by more than unit distance.
VAMP-2 is computed per protein from the soft codes, with ridge-regularized covariance matrices and Cholesky whitening, and averaged over the proteins in a batch and the lags in $\mathcal T$.
The \emph{judge} used in Task~1 is a second lens trained with the same recipe and another seed.
It is never used to request, guide or select structures.
The effect of the number of codes $K$ and of each lens objective is reported in \cref{sec:k,sec:lens-obj}.

\begin{table}[h]
\centering
\footnotesize
\setlength{\tabcolsep}{5pt}
\renewcommand{\arraystretch}{1.08}
\begin{tabular}{@{}>{\raggedright}p{3.1cm}>{\raggedright}p{5.6cm}>{\raggedright\arraybackslash}p{7.2cm}@{}}
\toprule
 & 4AA & mdCATH \\
\midrule
\multicolumn{3}{@{}l}{\textbf{Time-distance encoder $\phi_\omega$} (\cref{eq:metra})} \\
Input features & per residue: sin and cos of $\phi$, $\psi$, $\chi_{1\text{--}4}$ of the residue and its two neighbors with masks, residue type, position (74) & per residue: residue type, sin and cos of $\phi$, $\psi$, C$\alpha$ neighbor counts within 8 and 12\,\AA, distance to the centroid, share of start contacts kept (28); per domain: $R_g$, helix and strand fractions, $Q$ of the domain and of 8 sequence segments, C$\alpha$-RMSD to the start (13) \\
Architecture & per-residue MLP 74--256--256--4 & linear 28$\to$96, two message-passing layers on C$\alpha$ distances (Gaussian widths 6 and 12\,\AA), mean pooling; collective MLP 13$\to$64; output MLP 160--96--4 \\
Parameters & 86\,K & 98\,K \\
Embedding & 4 per residue (16 per peptide) & 4 \\
Constraint step $\Delta$ & 10\,ps & 1\,ns \\
Lags of the objective & up to 3 per step, $\LogU[10\,\text{ps},4\,\text{ns}]$ & $\{10, 50, 200\}$\,ns \\
Multiplier & \multicolumn{2}{l}{$\lambda_0=1$, $\lambda\leftarrow\mathrm{clip}(\lambda+0.05\cdot\text{violation},\,0,\,10^4)$} \\
Optimizer & Adam, learning rate $10^{-3}$ & Adam, learning rate $10^{-3}$, gradient clip 10 \\
Batch, iterations & 32 peptides $\times$ 256 frames, 8,000 & 4 domains $\times$ 128 frames, 3,000 \\
\midrule
\multicolumn{3}{@{}l}{\textbf{Code head $\mathbf q_\eta$} (\cref{eq:vamp})} \\
Input $h(x)$ & embedding of the residue and its neighbors, residue type, position (32) & pooled encoder features, collective features, embedding (164) \\
Architecture & MLP 32--128--12, one code per residue & MLP 164--128--12 \\
Codes $K$ & 12 per residue & 12 \\
VAMP lags $\mathcal T$ & $\LogU[10\,\text{ps},4\,\text{ns}]$ & $\{10, 50\}$\,ns \\
VAMP-2 estimate & \multicolumn{2}{l}{per protein, covariance ridge $10^{-4}I$, Cholesky whitening in float64} \\
Entropy weight $\beta$ & 0 & 0.1 \\
Optimizer & Adam, learning rate $10^{-3}$ & Adam, learning rate $10^{-3}$, gradient clip 10 \\
Batch, iterations & 32 peptides $\times$ 256 frames, 8,000 & 4 domains $\times$ 128 frames, 3,000 \\
\midrule
Training data & 2,800 training peptides (the rest for monitoring) & 4,068 training domains with $\le$300 residues, five replicas \\
Judge lens & \multicolumn{2}{l}{the same recipe with another seed} \\
\bottomrule
\end{tabular}
\caption{\textbf{Action lens hyperparameters.} Each lens is trained once and applied unchanged to every test protein, including domains longer than 300 residues (\cref{sec:lens-gen}). Numbers in parentheses are feature dimensions. The violation is the mean squared one-step move minus 1. The final weights are used.}
\label{tab:lens-hp}
\end{table}

\subsection{Action policy and auxiliary predictors}
\label{sec:policy-impl}

The action policy (\cref{eq:prior}) reads the lens representation, the current code and $\log\tau$.
On mdCATH it is trained on MD pairs that start at any time in a trajectory, with lags up to 128\,ns.
On 4AA it predicts the 12$^4$ combinations of residue codes autoregressively over the four residues, and its structure input is the lens embedding with the backbone torsions.
Before rollouts, it is adapted to each test peptide without any MD of that peptide.
The world model with the action off generates 200 short trajectories (10 calls of 2\,ns) from the start structure, and a copy of the policy is fine-tuned on their codes with an $\ell_2$ penalty toward the trained weights.
Two further predictors serve only Task~1 and the SS condition.
They never generate structures.
\emph{Target forecasters} predict from the start structure how often each code will be visited (\cref{sec:targets}).
On mdCATH, the forecaster has the policy's form but is trained on pairs that begin at the first frame, with times up to the end of the trajectory.
On 4AA, it predicts the next combination of residue codes from the current one and the sequence, without reading the structure, and is chained in 1\,ns steps.
The \emph{SS regressor} $\widehat s_\xi(x_0,t)$ of \cref{eq:ss-condition} predicts the helix-and-strand fraction at time $t$ from the start structure.
It shares the training pairs of the mdCATH forecaster.
\Cref{tab:policy-hp} lists the settings.

\begin{table}[h]
\centering
\footnotesize
\setlength{\tabcolsep}{4pt}
\renewcommand{\arraystretch}{1.08}
\begin{tabular}{@{}>{\raggedright}p{2.3cm}>{\raggedright}p{3.6cm}>{\raggedright}p{3.4cm}>{\raggedright}p{3.4cm}>{\raggedright\arraybackslash}p{3.4cm}@{}}
\toprule
 & Action policy, 4AA & Action policy, mdCATH & Target forecaster, 4AA & Forecaster and SS regressor, mdCATH \\
\midrule
Inputs & current codes, sequence, $\log\tau$, backbone torsions, lens embedding & $h(x_t)$, current code, $\log\tau$ (179) & current codes, sequence, $\log\tau$ (no structure) & $h(x_0)$, start code, $\log t$ (179) \\
Output & next codes, autoregressive over residues & code after $\tau$ & codes after 1\,ns & code at $t$; helix-and-strand fraction at $t$ \\
Architecture & MLP 229--512--512--12, dropout 0.1 & MLP 179--256--256--12 & MLP 165--512--512--12 & two MLP heads 179--256--256 \\
Training pairs & training peptides, $\tau\in\LogU[10\,\text{ps},4\,\text{ns}]$ & 240 pairs per training domain, any start, $\tau\le128$\,ns, log-uniform & training peptides & first frame of every training trajectory, $t$ up to its end \\
Loss & cross-entropy & cross-entropy & cross-entropy & cross-entropy + squared error \\
Optimizer & AdamW, $10^{-3}$, weight decay $10^{-2}$, cosine schedule & Adam, $10^{-3}$ & Adam, $10^{-3}$ & Adam, $10^{-3}$ \\
Batch, iterations & 4,096, 60,000 (checkpoint by validation loss) & 1,024, 6,000 & 4,096, 20,000 & 1,024, 6,000 \\
Per-peptide adaptation & $\le$500 steps, AdamW $10^{-4}$, batch 256, penalty 0.01, early stopping & none & none & none \\
\bottomrule
\end{tabular}
\caption{\textbf{Action policy and auxiliary predictors.} The policy is used in Task~2. The target forecasters only define Task~1 targets, and the SS regressor only supplies the SS condition of Task~2. Numbers in parentheses are input dimensions. On mdCATH, a lag is encoded as $\ell=\log(\tau/50\,\text{ns})/\log\tau_{\max}$ together with $\sin\pi\ell$ and $\cos\pi\ell$.}
\label{tab:policy-hp}
\end{table}

\subsection{World model}
\label{sec:wm-impl}

The world model inherits the architecture and residue representation of \mars.
On mdCATH it starts from the public \mars weights.
No 4AA weights of \mars are public, so we trained \mars on the 4AA training split with its official code and settings and used the checkpoint after 1,000 epochs.
Scored with the official 4AA evaluation code of \mars, its tree samples are as close to MD as the \mars paper reports or closer on all seven metrics (macrostate error .59 against .63).
This model is both the 4AA \mars baseline and the initialization of our 4AA world model.
Each residue of the future structure is represented relative to the same residue in the current structure by a rotation, a translation and seven torsion angles.
Missing torsions are excluded from the loss.
New modules are the lag embedding $e_\tau$ and the action embedding $e_a$ (\cref{eq:cond}), whose final layers are zero-initialized.
As in \mars, a second copy of the network predicts the side-chain torsions $\chi$ from the backbone output.
A small packing head adds a correction to the side-chain velocity from interatomic distances to the neighboring residues (the other three residues on 4AA, the 16 nearest on mdCATH).
The final model has about 69\,M parameters, of which 0.7\,M are new.
Training has a joint flow-matching stage and short refinement stages, summarized in \cref{alg:train} and \cref{tab:wm-hp}.

\paragraph{Joint flow matching.}
All network weights, $e_\tau$ and $e_a$ are trained together with \cref{eq:fm}.
With probability $p_\nullact$ a pair has an arbitrary separation and its lag is replaced by $\nullact$.
Otherwise $\tau$ is drawn log-uniformly and the later frame is taken from the same trajectory.
The action is the hindsight code of the later frame (\cref{eq:hindsight}) and is dropped to $\nullact$ at random.
On mdCATH, the SS condition of the action is the observed change in helix-and-strand fraction of the pair.
It comes with a flag marking it as known and is masked independently of the code, so that a request can name only the code.

\paragraph{Refinement.}
The side-chain torsion branch is retrained with \cref{eq:fm} while the backbone network is frozen.
Selected layers of the generator (\cref{tab:wm-hp}) are then fine-tuned with the energy score of Gneiting and Raftery (2007).
For a training pair we draw $S$ structures $\hat x^{(1)},\dots,\hat x^{(S)}$ with a stochastic version of the sampler, back-propagate through it, and minimize
\begin{equation}
\mathcal L_{\mathrm{ES}}=\frac1S\sum_{j}\big\|\hat x^{(j)}-x_{t+\tau}\big\|-\frac{1}{S(S-1)}\sum_{j<l}\big\|\hat x^{(j)}-\hat x^{(l)}\big\| ,
\label{eq:es}
\end{equation}
where $\|\cdot\|$ is the root-mean-square difference over atom coordinates.
The first term pulls samples toward the MD frame and the second keeps them apart, so the loss is lowest when the spread of the samples matches the uncertainty of the MD outcome.
Both refinement stages keep empty lags at rate $p_\nullact$.
On 4AA, a final action-conditioned stage retrains the lag and action embeddings and the side-chain branch with \cref{eq:fm} on MD pairs, with the backbone frozen, which restores the response to the requested code.
On mdCATH the action keeps its influence after the energy-score stage, so this stage is not needed.

\begin{algorithm}[h]
\caption{\method training}
\label{alg:train}
\small
\begin{algorithmic}[1]
\Require MD trajectories $\mathcal D$, \mars weights $\theta_0$, lag range $[\tau_{\min},\tau_{\max}]$, empty-lag rate $p_\nullact$
\State Train $\phi_\omega$ by \cref{eq:metra} \Comment{action lens}
\State Freeze $\phi_\omega$; train $\mathbf q_\eta$ by \cref{eq:vamp}; label every frame with $c_\eta(x)$
\State Train $\pi_\psi$ by \cref{eq:prior} on pairs from random times \Comment{action policy}
\State $\theta\gets\theta_0$; add zero-initialized $e_\tau$, $e_a$ \Comment{world model}
\Repeat
  \State Sample a trajectory and $t$; with prob.\ $p_\nullact$ take any later frame and set $\tau\gets\nullact$, else $\tau\sim\LogU[\tau_{\min},\tau_{\max}]$
  \State $a\gets$ hindsight action of the pair by \cref{eq:hindsight}; drop it to $\nullact$ at random
  \State Update all of $\theta$ with $\mathcal L_{\mathrm{FM}}$ (\cref{eq:fm}) conditioned by \cref{eq:cond}
\Until{a fixed number of steps}
\State Retrain side chains by \cref{eq:fm}; fine-tune by \cref{eq:es}; both keep $\nullact$ lags at rate $p_\nullact$ \Comment{refinement}
\State 4AA only: retrain lag and action embeddings and side chains by \cref{eq:fm}, backbone frozen
\State \Return $\omega,\eta,\psi,\theta$
\end{algorithmic}
\end{algorithm}

\begin{table}[t]
\centering
\footnotesize
\setlength{\tabcolsep}{5pt}
\renewcommand{\arraystretch}{1.06}
\begin{tabular}{@{}>{\raggedright}p{3.3cm}>{\raggedright}p{5.7cm}>{\raggedright\arraybackslash}p{5.95cm}@{}}
\toprule
 & 4AA & mdCATH \\
\midrule
\multicolumn{3}{@{}l}{\textbf{Architecture} (from \mars)} \\
Network & \multicolumn{2}{l}{5 invariant point attention layers and 5 trunk layers with residue and frame attention; hidden 384, FFN 1,536} \\
Residue representation & \multicolumn{2}{l}{21 numbers: frame offset (quaternion, translation) and sin, cos of 7 torsions, relative to the current residue} \\
Branches & \multicolumn{2}{l}{backbone network; a copy for side-chain torsions; a packing head on interatomic distances to neighboring residues} \\
Initialization & \mars trained on 4AA with its official code (1,000 epochs) & public \mars mdCATH weights \\
Lag embedding $e_\tau$ & $\log(1+\tau/\text{ps})$, MLP 1--384--384 & $\ell$, $\sin\pi\ell$, $\cos\pi\ell$ with $\ell=\log(\tau/50\,\text{ns})/\log128$, MLP 3--384--384 \\
Action embedding $e_a$ & four 12-way one-hot codes + flag, MLP 49--384--384 & one-hot code, $5b$, known flag, action flag; MLP 15--384--384 \\
Parameters (total / new) & 69.0\,M / 0.73\,M & 69.0\,M / 0.70\,M \\
\midrule
\multicolumn{3}{@{}l}{\textbf{Joint flow matching} (all weights)} \\
Iterations & 6,000 & 7,500 \\
Batch per update & 64 peptides, 8,192 pairs & 16 domains $\times$ 24 pairs, 256-residue crop \\
Optimizer & \multicolumn{2}{l}{AdamW, $(\beta_1,\beta_2)=(0.9, 0.999)$, weight decay 0, constant learning rate} \\
Learning rate & \multicolumn{2}{l}{$1\times10^{-5}$ for the \mars weights, $1\times10^{-4}$ for $e_\tau$ and $e_a$} \\
Gradient clip, EMA & 10, 0.99 & 1.0, 0.99 \\
Numerical precision & TF32 & TF32 \\
Lags & $\LogU[10\,\text{ps},4.1\,\text{ns}]$ & $\LogU[1,128]$\,ns, whole frames \\
Empty-lag rate $p_\nullact$ & 0.3, any two frames of a trajectory & 0.3, any two frames of a replica \\
Action dropout & 0.5 & 0.5; SS condition masked with 0.5, independently \\
\midrule
\multicolumn{3}{@{}l}{\textbf{Side-chain stage} (backbone frozen)} \\
Iterations, batch & 2,000, 4,096 pairs & 2,000, 4 domains $\times$ 24 pairs \\
Learning rate & \multicolumn{2}{l}{$1\times10^{-4}$ packing head and output layer, $1\times10^{-5}$ rest of the side-chain branch} \\
\midrule
\multicolumn{3}{@{}l}{\textbf{Energy-score stage} (\cref{eq:es})} \\
Updates & 100 & 100 \\
Pairs $\times$ draws $S$ per update & 64 $\times$ 8 & 16 $\times$ 4, 128-residue crop \\
Sampler inside the loss & \multicolumn{2}{l}{stochastic Heun, 256 steps, gradients through the whole sampler} \\
Trained, learning rate & \multicolumn{2}{l}{side-chain branch $10^{-5}$; last 2 backbone trunk layers, output layer and $e_\tau$ $10^{-6}$} \\
Loss & \multicolumn{2}{l}{flow matching of both branches + energy score} \\
\midrule
\multicolumn{3}{@{}l}{\textbf{Action stage} (4AA only, backbone network frozen)} \\
Iterations, batch & 3,000, 2,048 pairs & not used \\
Learning rate & $10^{-4}$ for $e_\tau$, $e_a$ and packing head, $10^{-5}$ side-chain network & \\
\midrule
\multicolumn{3}{@{}l}{\textbf{Sampling}} \\
Integrator & RK4, 40 steps & dopri5, atol $10^{-6}$, rtol $10^{-3}$ (as \mars) \\
Guidance weight $w$ (\cref{eq:cfg}) & 1 & 3 on the backbone, 1 on side chains \\
Task~1 call & \multicolumn{2}{l}{lag $\nullact$, action $=\mathrm{onehot}(D)$, first draw scored} \\
Task~2 rollouts & 200 trajectories $\times$ 50 calls of 2\,ns, 10,000 frames & 2 groups $\times$ 50 trajectories, $\le$5 calls, 500 frames \\
\midrule
Hardware, time & one RTX PRO 6000, about 4\,h in total & one B200, about 8\,h in total \\
\bottomrule
\end{tabular}
\caption{\textbf{World model hyperparameters.} The guidance weight was chosen on development proteins by the same rule for both datasets. Its sensitivity is reported in \cref{sec:w}, and the two parts of the mdCATH action are ablated in \cref{sec:cond-abl}.}
\label{tab:wm-hp}
\end{table}

\subsection{Relaxation}
\label{sec:relax}

Generated domain structures are relaxed with
\begin{equation}
\mathcal R(\tilde x)=\arg\min_{y}\,E_{\text{amber}}(y)+\tfrac{\kappa}{2}\textstyle\sum_i\|y_{\mathrm{CA},i}-\tilde x_{\mathrm{CA},i}\|^2 ,
\label{eq:relax}
\end{equation}
with the settings of \cref{tab:relax}.
We ported the OpenMM energy to PyTorch so that a batch of structures is minimized on the GPU in one call.
In double precision, every energy term of the port matches OpenMM to a relative error below $10^{-7}$.
In Task~2 the relaxation runs after every call, so the next call starts from a relaxed structure.
Every relaxed baseline (\mars{}+R after sampling or inside the tree, Hybrid+R) uses the same minimizer.
On 48 development domains, relaxing inside the rollout loop improves RMSF, $R_g$ and MSM JSD over the same rollouts without relaxation (by .033, .029 and .041, all better) and lowers the share of frames with overlapping C$\alpha$ atoms from .78 to .06.
Peptides need no relaxation.

\begin{table}[h]
\centering
\footnotesize
\setlength{\tabcolsep}{6pt}
\begin{tabular}{@{}ll@{}}
\toprule
Force field, solvent & Amber14, GBn2 implicit solvent, no cutoff \\
Preparation & hydrogens and terminal oxygen added with PDBFixer \\
Restraint & C$\alpha$ atoms, $\kappa=10$\,kcal\,mol$^{-1}$\,\AA$^{-2}$ \\
Optimizer & batched L-BFGS (history 6), Armijo line search with at most 8 trials, maximum step 0.2\,nm \\
Stopping & force below 10\,kJ\,mol$^{-1}$\,nm$^{-1}$ or 500 iterations \\
Bond lengths & hydrogen bonds held by a penalty, then projected \\
Short distances & nonbonded energy continued linearly below $\max(\sigma/2,\,0.05\,\text{nm})$ \\
Passes & one per generated structure (per call in Task~2) \\
\bottomrule
\end{tabular}
\caption{\textbf{Relaxation settings} for generated mdCATH structures.}
\label{tab:relax}
\end{table}

\subsection{Baselines}
\label{sec:baselines}

\paragraph{\mars.}
We use the official code, the public mdCATH weights and, on 4AA, the model we trained with the official code (\cref{sec:wm-impl}).
On mdCATH, each domain gets 500 structures from the official two-level tree of jumps between MSM states, which starts from the start structure.
\mars{}+R applies our relaxation either after sampling or to every sample inside the tree, before it seeds the next level.
On 4AA, \mars rollouts chain its jumps from the start structure, and the \mars tree uses its official tree sampling.

\paragraph{\mars{}$\oplus$MDGen-20 and the MDGen-20 chain.}
No MDGen-20 weights for mdCATH are public, so we trained MDGen-20 on the same training split, initialized from the \mars mdCATH weights (\cref{tab:mdgen-hp}).
Our hybrid reproduces the \mars paper's hybrid row on the seven metrics of its main table (\cref{tab:mdgen-repro}).
Each call generates a window of 20 frames at 1\,ns spacing. The MDGen-20 chain starts from the start structure and conditions each window on the last frame of the previous one, giving 475\,ns over 25 calls.

\paragraph{PLaTITO.}
We use the public 36M checkpoint, selected by its validation score, with C$\alpha$ inputs and the lags of our rollouts.
Its training MD includes 422 of our 495 test domains, so it is compared only on the other 73 (\cref{sec:platito}).

\paragraph{BioEmu.}
For Task~1 we draw 100 samples per domain from the sequence with BioEmu 1.1 and score their backbones with the same judge.
BioEmu has no temperature input.

\paragraph{Classifier guidance.}
Guided baselines add $s\,\nabla\log q_\eta(D\mid\hat x_1)$ to the velocity, where $s$ is the guidance strength and $\hat x_1$ is the clean structure predicted from the current sample at flow time $u$.
The gradient of each residue is clipped to norm $c$ ($c=1$ unless stated), and guidance acts only for $u$ in a window $[u_{\min},u_{\max}]$.
On 4AA, both generators are integrated with 40 RK4 steps and guided with $s=4$ in $[0, 0.8]$.
On mdCATH, the lens counts residue contacts with hard distance cutoffs.
\mars is integrated with 40 RK4 steps and guided with $s=4$ in $[0.5, 1]$, and our generator is guided on the backbone with $s=4$ in $[0, 0.8]$.
Each window was chosen on development domains.
Tuned guidance searches the strength, the window, the clip and, on mdCATH, smooth contact gradients, in which each cutoff is replaced by a sigmoid of width 0.5\,\AA\ in the backward pass.
It keeps the setting with the highest judge acceptance on development proteins (\cref{sec:tuned}).

\begin{table}[h]
\centering
\footnotesize
\setlength{\tabcolsep}{6pt}
\begin{tabular}{@{}ll@{}}
\toprule
Architecture & \mars network with 20-frame windows (34\,M parameters), initialized from the \mars mdCATH weights \\
Data & mdCATH training split at 450\,K, random replica and 20-frame window per item, 256-residue crop \\
Optimizer & Adam, learning rate $10^{-4}$, gradient clip 1, EMA 0.999 \\
Batch size, iterations & 4, 55,000 (stopped by validation loss) \\
Sampling & dopri5, one window of 20 frames per call \\
\bottomrule
\end{tabular}
\caption{\textbf{MDGen-20 trained on mdCATH} for the hybrid and chain baselines.}
\label{tab:mdgen-hp}
\end{table}

\begin{table}[h]
\centering
\footnotesize
\setlength{\tabcolsep}{4pt}
\begin{tabular}{@{}lcccccccc@{}}
\toprule
 & Diversity $r$\up & Global RMSF $r$\up & Per-target RMSF $r$\up & RMSF JSD\down & $R_g$ JSD\down & SS JSD\down & MSM JSD\down & $\Delta G$ MAE\down \\
\midrule
\mars paper & .63 & .69 & .83 & .24 & .13 & .11 & .24 & 1.02 \\
Our reproduction & .626 & .693 & .826 & .343 & .131 & .124 & .246 & 1.085 \\
\bottomrule
\end{tabular}
\caption{\textbf{\mars{}$\oplus$MDGen-20 reproduction} on the \mars test set (493 domains). The seven metrics reported in the main table of the \mars paper match within the tolerance we fixed before comparing. RMSF JSD, reported only in its appendix, is higher in our reproduction.}
\label{tab:mdgen-repro}
\end{table}

\subsection{Evaluation}
\label{sec:eval}

All distances are in \AA\ and all scores are computed per protein before averaging, unless stated otherwise.
For two histograms $p$ and $q$ on a common grid, $\mathrm{JSD}(p,q)=\tfrac12\mathrm{KL}(p\,\|\,m)+\tfrac12\mathrm{KL}(q\,\|\,m)$ with $m=\tfrac12(p+q)$.

\paragraph{Native contacts.}
For the start structure $x_{\mathrm{ref}}$ (frame 0 of the domain's MD), let $\mathcal C$ be the heavy-atom pairs of residues at least three apart that lie within 10\,\AA, with reference distances $d^{\mathrm{ref}}_c$.
The native-contact fraction of a structure $x$ is
\begin{equation}
Q(x)=\frac{1}{|\mathcal C|}\sum_{c\in\mathcal C}\Big[1+\exp\!\big(\beta_Q\,(d_c(x)-\lambda_Q\,d^{\mathrm{ref}}_c)\big)\Big]^{-1},\qquad \beta_Q=5\,\text{\AA}^{-1},\ \lambda_Q=1.2 .
\label{eq:q}
\end{equation}
The still-native threshold $Q^\ast$ of a domain is the deepest minimum of a kernel density estimate of $Q$ over all frames of its five MD replicas.

\paragraph{Official \mars metrics (\cref{tab:task2}).}
We use the official evaluation code of \mars without changes.
\begin{itemize}\itemsep0pt
\item \emph{Diversity $r$}: Pearson correlation across domains between the mean pairwise C$\alpha$-RMSD of the generated frames and that of random pairs of MD frames.
\item \emph{RMSF}: per heavy atom, after superposition on the first MD frame. \emph{Global RMSF $r$} is the Pearson correlation over all atoms of all domains, \emph{per-target RMSF $r$} the median over domains of the per-domain correlation, and \emph{RMSF JSD} the mean over domains of the JSD between RMSF histograms (50 bins, base 2).
\item \emph{$R_g$ JSD} and \emph{SS JSD}: JSD (100 bins, natural log) between the per-frame radius of gyration, or the per-frame fraction of residues in DSSP states H, G, I, E or B, of generated and MD frames, averaged over domains.
\item \emph{MSM JSD}: $k$-means with 10 states on ($R_g$, SS fraction) is fitted to the MD frames. The stationary distributions of reversible MSMs (lag one frame) estimated from MD and from the generated frames are compared by JSD.
\item \emph{$\Delta G$}: with $p_{\mathrm{fold}}=\overline{\sigma\big(20\,(Q-Q^\ast)\big)}$ averaged over frames, $\Delta G=-k_BT\ln\!\big(p_{\mathrm{fold}}/(1-p_{\mathrm{fold}})\big)$ at $T=450$\,K. MAE and Pearson $r$ are taken across domains.
\item \emph{CA overlap}: share of frames with two C$\alpha$ atoms at least three residues apart closer than 3\,\AA.
\item \emph{MD (oracle)}: one replica scored as the generated ensemble against the other four, averaged over the five choices.
\end{itemize}

\paragraph{Clock metrics (\cref{tab:clock}).}
For trajectory $n$ of a domain, sampled at times $t_1<t_2<\dots$ on the 50\,ns grid, the still-native fraction is
\begin{equation}
S(t)=\frac1N\sum_{n=1}^{N}\ \prod_{t_k\le t}\mathbf 1\big[Q(x^{(n)}_{t_k})>Q^\ast\big].
\label{eq:surv}
\end{equation}
For MD the same product is estimated with Kaplan--Meier over the five replicas, because some replicas end before 500\,ns.
With $\bar S(t)$ the mean over domains, the \emph{$S(t)$ error} is $\frac{1}{|\mathcal G|}\sum_{t\in\mathcal G}|\bar S_{\mathrm{model}}(t)-\bar S_{\mathrm{MD}}(t)|$ over $\mathcal G=\{50,100,\dots,500\}$\,ns.
\begin{itemize}\itemsep0pt
\item \emph{Unfold error}: per domain, $|p^{\mathrm{model}}_{\mathrm{unf}}-p^{\mathrm{MD}}_{\mathrm{unf}}|$, where $p_{\mathrm{unf}}$ is the probability that a frame with $Q>Q^\ast$ at $t$ has $Q\le Q^\ast$ at $t+100$\,ns, averaged over the domains with such frames.
\item \emph{RMSD error}: per domain, the mean over $\mathcal G$ of $|\overline{\mathrm{RMSD}}_{\mathrm{model}}(t)-\overline{\mathrm{RMSD}}_{\mathrm{MD}}(t)|$, where $\overline{\mathrm{RMSD}}(t)$ is the mean C$\alpha$-RMSD to the start structure at $t$.
\item \emph{Order $\rho$}: Spearman correlation across domains between the model's and MD's change of mean $Q$ from 50 to 450\,ns (MD: frames 25--75 and 425--475\,ns).
\item \emph{Drift}: with the per-domain error $e(t)=|\overline Q_{\mathrm{model}}(t)-\overline Q_{\mathrm{MD}}(t)|$, the drift is the mean of $e$ over $t\in\{450,500\}$ minus its mean over $t\in\{50,100\}$, averaged over domains. The SS drift uses the helix-and-strand fraction.
\end{itemize}

\paragraph{Forecasts (\cref{fig:forecast}).}
For a source frame, $m=4$ draws give values $y_1,\dots,y_m$ of $Q$ or of the helix-and-strand fraction, and $y$ is the MD value $\tau$ later. We use the unbiased CRPS
\begin{equation}
\mathrm{CRPS}=\frac1m\sum_{i}|y_i-y|-\frac{1}{2m(m-1)}\sum_{i\ne j}|y_i-y_j| .
\label{eq:crps}
\end{equation}
The judge hit is the share of draws whose judge code equals that of the MD frame.

\paragraph{State definitions and the policy (\cref{tab:lens,tab:policy}).}
VAMP-2 (\cref{eq:vamp}, without the entropy term) uses MD that was held out from every fit: two of the five mdCATH trajectories (lag 50\,ns) and the second half of each 4AA trajectory (lag 1\,ns).
For the Markov score, transition matrices $T(\tau)$ and $T(k\tau)$ are counted on the held-out MD (counts $+0.5$), and $\pi$ is the empirical state distribution:
\begin{equation}
R_{\mathrm{CK}}=1-\frac{\sum_i \pi_i\,\mathrm{TV}\big([T(\tau)^k]_{i\cdot},\,T(k\tau)_{i\cdot}\big)}{\sum_i \pi_i\,\mathrm{TV}\big(\pi,\,T(k\tau)_{i\cdot}\big)} ,
\label{eq:rck}
\end{equation}
where TV is the total-variation distance, $\tau=50$\,ns and $k=2$ on mdCATH, and $\tau=1$\,ns and $k=4$ on 4AA.
$R_{\mathrm{CK}}=1$ when $T(\tau)^k$ predicts the long-lag transitions exactly, and 0 when it predicts no more than the stationary distribution.
Clusterings are fit with 12 states on MD outside the scored segment.
\mars states follow \mars: 10 states per protein, $k$-means on $R_g$ and SS content for mdCATH and TICA, MSM and PCCA+ for 4AA.
A code forecast $p(\cdot)$ is scored by its perplexity $\exp\!\big(-\overline{\log p(c_{t+\tau})}\big)$ and by the share of sources whose most probable code is the code MD reaches (top-1).

\paragraph{Task 1 (\cref{tab:task1}).}
For a draw $\hat x$ of a request with target $D$,
\begin{equation}
\begin{aligned}
\mathrm{Acc.}&=\mathbf 1\big[c_{\mathrm{judge}}(\hat x)=D\big]\cdot\mathbf 1[\hat x\ \text{valid}],\qquad
\mathrm{MD}=\mathbf 1\big[\mathrm{nn}(\hat x)\in D\big]\cdot\mathbf 1[\hat x\ \text{valid}],\\
\mathrm{Str.}_q&=\mathrm{MD}\cdot\mathbf 1\Big[\min_{y\in D}\,d(\hat x,y)\le\rho_q\Big],
\end{aligned}
\label{eq:task1-metrics}
\end{equation}
where $c_{\mathrm{judge}}$ is the judge's code, $\mathrm{nn}(\hat x)$ the nearest MD frame of the protein, $y\in D$ the MD frames of the target and $d$ the distance in 48 torsion features (4AA) or in the C$\alpha$ distances of 2,000 random residue pairs at least three apart (mdCATH).
Valid means no heavy-atom pair closer than 1.5\,\AA\ (4AA) or no C$\alpha$ overlap after relaxation (mdCATH).
The cutoff $\rho_q$ is set from MD alone. It is the $q$-th percentile, over target frames, of the distance from a target frame to the nearest target frame of another visit (4AA) or another replica (mdCATH).
Rates are averaged over requests, then over pairs or domains.

\paragraph{4AA Task 2 (\cref{tab:4aa}).}
We use the official 4AA evaluation code of \mars.
Torsion JSD compares histograms of each backbone or side-chain torsion (100 bins), TICA-0 and TICA-0,1 the first TICA coordinate (100 bins) and the first two jointly ($50\times50$ bins), and MSM the stationary distributions of MSMs on 10 states fitted to MD.
For these four, the code reports the Jensen--Shannon distance, the square root of the JSD.
The macrostate error is the mean over the 10 states of $|\Delta G_{\mathrm{model}}-\Delta G_{\mathrm{MD}}|$ with $\Delta G=-k_BT\ln\max(p,10^{-4})$, where $p$ is the population of the state.

\paragraph{Statistics.}
Differences are paired per protein.
Intervals come from 10,000 bootstrap resamples over proteins, and from 2,000 for the official mdCATH metrics. On 4AA, all targets of a peptide are resampled together.
A model \emph{outperforms} another when it is better on at least one metric and worse on none.

\section{Action lens and action policy}
\label{sec:lens-app}

Without any MD of the test protein, the lens gives the best state definitions on both datasets.
On mdCATH it reaches twice the VAMP-2 of zero-shot clusterings, about the score of clusterings refit on the protein's own MD, and the main lens beats a binning of native contacts on both scores.
On 4AA its VAMP-2 exceeds even that of clusterings refit on each peptide's MD.
Its codes are more Markov-consistent than zero-shot $k$-means at every lag from 1 to 50\,ns and transfer to domains longer than any seen in training.
Used as actions, they give a better action policy than $k$-means codes, and rollouts with better $R_g$, MSM states and fewer overlaps.

\subsection{Extended state-definition table}
\label{sec:lens-full}

Both lens seeds have the best scores among the definitions that need no MD of the test protein, except mdCATH VAMP-2, where the second seed (.89) is just below the $Q$ bins (.91).
\Cref{tab:lens-full} extends \cref{tab:lens} with the second lens seed and with hand-made state definitions: 12 quantile bins of the native-contact fraction $Q$ on mdCATH, and per-residue Ramachandran basins ($\alpha$, $\beta$, $\alpha_L$, other) on 4AA.
A one-coordinate binning of $Q$ is a strong baseline on mdCATH, because partial unfolding dominates at 450\,K, but the lens is still higher on both scores.

\begin{table}[h]
\centering
\footnotesize
\setlength{\tabcolsep}{5pt}
\begin{tabular}{@{}lcccc@{}}
\toprule
& \multicolumn{2}{c}{4AA} & \multicolumn{2}{c}{mdCATH} \\
\cmidrule(lr){2-3}\cmidrule(l){4-5}
State definition & VAMP-2\up & Markov\up & VAMP-2\up & Markov\up \\
\midrule
\multicolumn{5}{@{}l}{\emph{Zero-shot: no MD of the test protein}} \\
\quad Lens, seed 1 (main paper) & \second{4.19} & \best{.072} & \best{1.00} & \best{.68} \\
\quad Lens, seed 2 (judge) & \best{4.35} & \second{.070} & .89 & \second{.67} \\
\quad $Q$ bins (mdCATH) / Ramachandran basins (4AA) & .69 & .044 & \second{.91} & .66 \\
\quad $k$-means & 2.48 & .062 & .47 & .66 \\
\quad TICA $\to$ $k$-means & 1.31 & .044 & .34 & .63 \\
\midrule
\multicolumn{5}{@{}l}{\emph{Built from the test protein's own MD}} \\
\quad \mars states$^\dagger$ & 1.17 & .210 & .56 & .47 \\
\quad $k$-means & 2.62 & .051 & 1.04 & .56 \\
\quad TICA $\to$ $k$-means & 2.25 & .063 & 1.01 & .55 \\
\bottomrule
\end{tabular}
\caption{\textbf{State definitions scored on held-out MD} (medians over 100 test peptides and 495 test domains). Bold and underline rank the zero-shot definitions. $^\dagger$Per peptide. The lens minus the $Q$ bins is $+.068$ [$+.045$, $+.090$] in VAMP-2 and $+.038$ [$+.027$, $+.049$] in Markov score on mdCATH. Ramachandran basins give 4 states per residue (16 indicators per peptide) and the lens 12 (48).}
\label{tab:lens-full}
\end{table}

\subsection{Number of codes}
\label{sec:k}

$K=12$ sits where the score saturates.
\Cref{tab:k} varies $K$ on the 515 development domains of mdCATH.
VAMP-2 rises steeply up to 12 codes and slowly after, while the number of codes in use stays at 8--10.
Codes also become less persistent as $K$ grows.

\begin{table}[h]
\centering
\footnotesize
\setlength{\tabcolsep}{6pt}
\begin{tabular}{@{}lccccc@{}}
\toprule
$K$ & 4 & 6 & \textbf{12} & 24 & 48 \\
\midrule
VAMP-2 at 50\,ns (seed 1 / 2)\up & .54 / .57 & .75 / .72 & 1.02 / .95 & 1.08 / 1.11 & 1.12 / 1.19 \\
Codes in use (seed 1 / 2) & 4 / 4 & 5 / 5 & 8 / 8 & 8 / 9 & 9 / 10 \\
P(code changes within 1\,ns) & .05 / .06 & .11 / .11 & .19 / .18 & .20 / .22 & .22 / .24 \\
\bottomrule
\end{tabular}
\caption{\textbf{Number of codes $K$} (mdCATH development domains, hard codes).}
\label{tab:k}
\end{table}

\subsection{Lens objectives}
\label{sec:lens-obj}

The VAMP-2 head drives the 4AA score, and the time-distance embedding makes the codes persistent and stable across seeds.
\Cref{tab:lens-obj} removes one lens objective at a time and reports the mean over three seeds.
Without the time-distance embedding, the code head is trained by VAMP-2 on a trainable encoder.
Without the VAMP-2 head, codes are $k$-means clusters of the embedding.
The VAMP-2 head drives the score on 4AA (4.23 against 1.60 without it), higher on every test peptide in all three seeds.
The embedding makes mdCATH codes more persistent, with fewer code changes within 1\,ns in all three seeds (.182 vs .218).
It also makes the 4AA score stable across seeds (4.15 to 4.35, against 1.77 to 5.01 without it).

\begin{table}[h]
\centering
\footnotesize
\setlength{\tabcolsep}{5pt}
\begin{tabular}{@{}lcccccc@{}}
\toprule
& \multicolumn{3}{c}{4AA} & \multicolumn{3}{c}{mdCATH} \\
\cmidrule(lr){2-4}\cmidrule(l){5-7}
Lens & VAMP-2\up & Markov\up & Codes in use & VAMP-2\up & Markov\up & P(change, 1\,ns)\down \\
\midrule
Full lens & \best{4.23} & .069 & 41.7 & \second{.97} & \best{.679} & \best{.182} \\
No time-distance embedding & \second{3.62} & \best{.098} & 42.0 & \best{1.04} & .669 & .218 \\
No VAMP-2 head & 1.60 & \second{.086} & 21.7 & .89 & \second{.674} & \second{.208} \\
\bottomrule
\end{tabular}
\caption{\textbf{Lens objectives} on the test sets (held-out MD, medians as in \cref{tab:lens}, mean over three seeds).}
\label{tab:lens-obj}
\end{table}

\subsection{Generalization of the codes}
\label{sec:lens-gen}

\paragraph{Long domains.}
The lens transfers to domains longer than any it was trained on.
The mdCATH lens is trained on domains of at most 300 residues.
On the 23 development domains longer than that, its VAMP-2 exceeds the zero-shot TICA $\to$ $k$-means baseline by $+1.12$ [$+.94$, $+1.28$], higher on all 23, a larger margin than on shorter domains ($+.56$).

\paragraph{What the codes track.}
On 467 test domains, the code of a frame explains 87\% of the variance of the native-contact fraction $Q$ across all frames and 75\% of the variance of the C$\alpha$-RMSD to the start, but only 2--3\% of helix or strand content, which differs between domains.
Codes therefore divide partial unfolding into stages on a scale shared across domains.

\paragraph{Consistency across lags.}
Using all five MD replicas of the 495 test domains, the codes are more Markov-consistent than zero-shot $k$-means at every lag from 1 to 50\,ns (Chapman--Kolmogorov score, two steps: $+.038$ at 1\,ns up to $+.056$ at 10\,ns, all better).

\subsection{Action policy}
\label{sec:policy-app}

\begin{figure}[h]
\centering
\includegraphics[width=.8\linewidth]{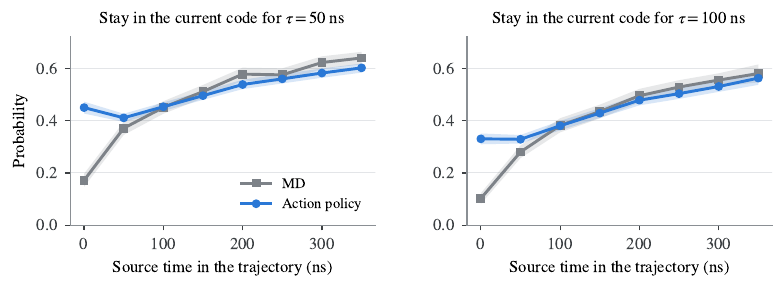}
\caption{\textbf{Calibration of the action policy} (mdCATH test). Probability that the code is unchanged after $\tau$, predicted by the policy and observed in MD, by the time of the source frame. Bands: 95\% intervals over domains. The policy is calibrated from 100\,ns on and too persistent only at the folded start.}
\label{fig:policy-calib}
\end{figure}

The action policy forecasts MD's next code better than every zero-shot reference (\cref{tab:policy-full}).
Keeping the current code is far worse than the policy.
We count transitions without assuming reversibility, because a reversible MSM fitted to the protein's own MD, the standard estimator, reaches a perplexity of only 10.0 and 13.0. Unfolding at 450\,K rarely reverses, so many states drop out of its connected set.
The policy built on lens codes also gains more over the protein's own transition matrix than a policy built on zero-shot $k$-means codes (by $+.022$ and $+.058$ nats of log score at 50 and 100\,ns, both better).
\Cref{fig:policy-calib} shows the calibration of the probability to stay in the current code.
It matches MD from 100\,ns into a trajectory, and overestimates persistence only at the folded start, the cause of the late start in \cref{fig:clock}.

\begin{table}[h]
\centering
\footnotesize
\setlength{\tabcolsep}{6pt}
\begin{tabular}{@{}lcccc@{}}
\toprule
 & \multicolumn{2}{c}{$\tau=50$\,ns} & \multicolumn{2}{c}{$\tau=100$\,ns} \\
\cmidrule(lr){2-3}\cmidrule(l){4-5}
Predictor & Perpl.\down & Top-1\up & Perpl.\down & Top-1\up \\
\midrule
\multicolumn{5}{@{}l}{\emph{Zero-shot: no MD of the test protein}} \\
\quad \textbf{Action policy (ours)} & \best{3.10} & \best{.58} & \best{3.62} & \best{.53} \\
\quad Transitions, training MD & \second{3.74} & \second{.53} & \second{4.35} & \second{.47} \\
\quad Keep the current code & 6.09 & .52 & 7.04 & .44 \\
\quad Code frequencies & 8.94 & .33 & 8.53 & .35 \\
\midrule
\multicolumn{5}{@{}l}{\emph{Built from the test protein's own MD}} \\
\quad Transitions, own MD & 3.23 & .58 & 3.75 & .55 \\
\bottomrule
\end{tabular}
\caption{\textbf{The action policy as a forecaster}, extended (mdCATH test, sources every 10\,ns). Bold and underline rank the zero-shot predictors. The policy's log score is higher than the own-MD transitions by $+.042$ [$+.024$, $+.060$] at 50\,ns and $+.034$ [$+.008$, $+.060$] at 100\,ns.}
\label{tab:policy-full}
\end{table}

\clearpage
\section{Task 1: steering to a rare state}
\label{sec:task1-app}

\subsection{Targets, requests and acceptance}
\label{sec:targets}

\paragraph{Targets.}
Targets are chosen from forecasts made from the start structure alone (\cref{sec:policy-impl}).
On 4AA, 64 chains of the code forecaster start from each of 16 start structures and run for 100 steps of 1\,ns.
The occupancy of each code combination over steps 11--100 is computed, and the three combinations other than the start code whose occupancy lies in 0.1--0.5\% and is closest to 0.25\% become three targets.
On mdCATH, the target is the code other than the start code whose forecast occupancy, averaged over 50--500\,ns, lies in 0.5--5\% and is closest to 2\%.
It is therefore rare on average over 50--500\,ns, not only early.

\paragraph{Eligibility.}
Before any request, a protein qualifies only if its MD contains the target often enough and the judge recognizes the target in those frames.
On 4AA the target must appear in at least 5 frames over at least 2 separate visits, and on mdCATH in at least 10 frames.
In both cases the judge must read the target in at least 30\% of those frames.
173 of 300 peptide--target pairs (56, 59 and 58 for the three targets) and 358 of 495 domains qualify.
We use 60 randomly drawn domains, and \cref{sec:more-domains} adds the remaining 298.

\paragraph{Independence of the judge.}
The judge is not a copy of the request lens.
On the MD frames of the 495 test domains, the two lenses agree on 53\% of frames after the best one-to-one matching of their codes.
On qualifying proteins the judge reads the target in a median 69\% (4AA) and 62\% (mdCATH) of target MD frames, and on mdCATH in a median 3\% of other frames.
The judge reads the action's draws as the target as often as the request lens does (4AA .47 vs .43, mdCATH .146 vs .134).
Guidance on our generator, which follows the request lens, reaches the target by that lens in .28 of draws on 4AA but by the judge in only .17.

\paragraph{Requests and acceptance.}
4AA requests use 16 start structures with 32 requests each (512 per pair) and mdCATH requests 100 per domain.
Each request is one call and its first draw is scored.
A structure is accepted if the judge reads the target and it has no heavy-atom pair closer than 1.5\,\AA\ (4AA) or no overlapping C$\alpha$ atoms after relaxation (mdCATH).
The overlap column of 4AA reports the stricter deep van der Waals clash, a non-bonded heavy-atom pair closer than the sum of their van der Waals radii minus 1\,\AA.
\Cref{eq:task1-metrics} gives the formulas.
For MD-neighbor acceptance, the nearest MD frame is found in torsion space (4AA) or C$\alpha$ distance space (mdCATH).
Structural success additionally requires this frame to lie within the cutoff that 95\% of target MD frames meet with respect to target frames from another visit (4AA) or another replica (mdCATH).
On mdCATH 4 targets occur in a single replica, so structural success uses 56 domains.

\subsection{Full results}
\label{sec:task1-full}

\begin{figure}[h]
\centering
\includegraphics[width=.72\linewidth]{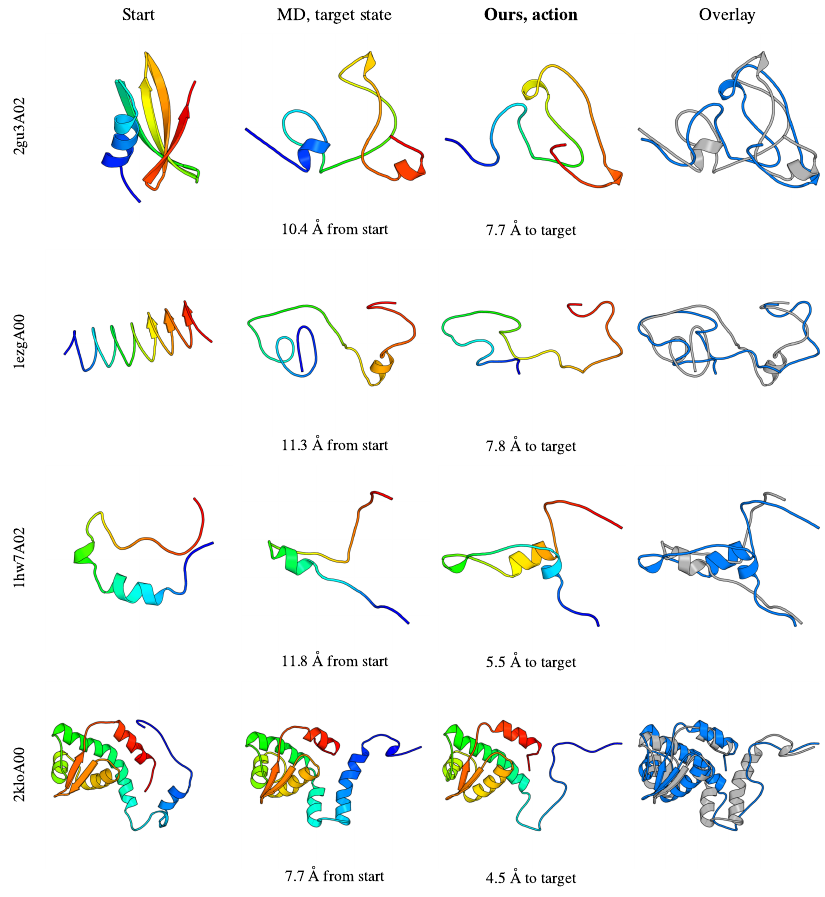}
\caption{\textbf{Task 1 structures on mdCATH test} (selected for clarity). Start: the request's start structure. MD, target state: the MD frame of the target state closest to the shown draw, with its C$\alpha$-RMSD to the start. Ours, action: the accepted draw closest to an MD frame of the target state, from a rerun of the test with the same model and settings, with its C$\alpha$-RMSD to that frame. Overlay: the draw (blue) on the MD frame (grey). Colors run from the N-terminus (blue) to the C-terminus (red).}
\label{fig:task1-gallery}
\end{figure}

\begin{figure}[h]
\centering
\includegraphics[width=\linewidth]{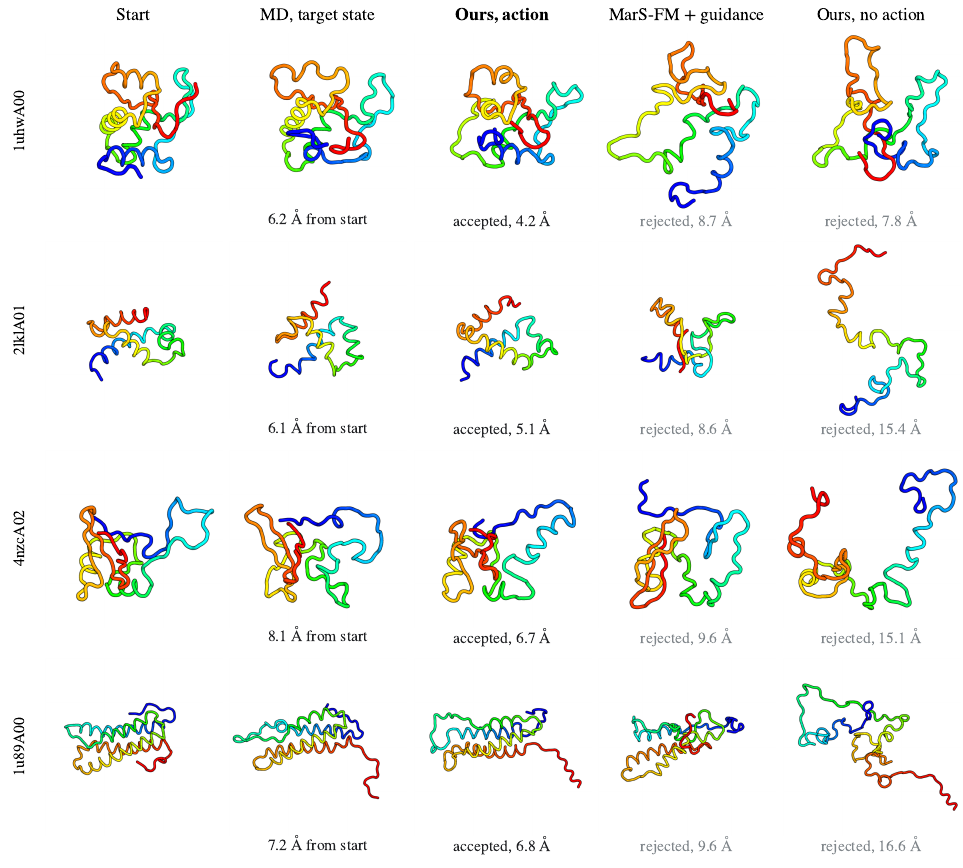}
\caption{\textbf{One call of each tool on the same request} (mdCATH test, selected for clarity). Each row is one request, and the three draws are its scored first draws with the action, with guided \mars (setting of \cref{tab:task1}) and with our generator without the action. Below each draw: the judge's verdict and the C$\alpha$-RMSD to the nearest MD frame of the target state. MD, target state: the MD frame of the target state closest to the action's draw, with its C$\alpha$-RMSD to the start. C$\alpha$ traces, colored from the N-terminus (blue) to the C-terminus (red).}
\label{fig:task1-onecall}
\end{figure}

The action leads guided \mars at every structural-success cutoff, the 90th, 95th and 99th percentiles (\cref{tab:task1-4aa,tab:task1-md}).
On 4AA the action leads on each of the three targets (\cref{tab:task1-targets}) and on 164 of the 173 pairs.
On mdCATH, BioEmu, which samples equilibrium ensembles from the sequence, reaches the target in .048 of 100 samples per domain, against .146 for one call with the action ($+.099$ [$+.054$, $+.147$]).
\Cref{fig:task1-gallery} shows accepted draws on four mdCATH domains next to the MD frame of the target state closest to them.
The target states lie 7.7--11.8\,\AA\ from the start, and the draws come within 4.5--7.8\,\AA\ of an MD frame of the state.
\Cref{fig:task1-onecall} compares one call of each tool on the same request, with the draws scored in the test.
On 80\% of the 344 domains with structural success, the action's draws lie closer to the target state than those of guided \mars (median C$\alpha$-RMSD per domain), and on 88\% closer than those of our generator without the action.

\begin{table}[h]
\centering
\footnotesize
\setlength{\tabcolsep}{5pt}
\begin{tabular}{@{}lcccccc@{}}
\toprule
 & Acc.\up & MD\up & Str.$_{90}$\up & Str.$_{95}$\up & Str.$_{99}$\up & Ovl.\down \\
\midrule
\textbf{Ours, action} ($w=1$) & \best{.473} & \best{.340} & \best{.316} & \best{.324} & \best{.333} & \best{.024} \\
Ours + guidance & \second{.171} & \second{.130} & \second{.106} & \second{.112} & \second{.120} & .118 \\
\mars + guidance & .139 & .106 & .086 & .091 & .097 & .114 \\
Ours, no action & .008 & .005 & .004 & .004 & .004 & \second{.028} \\
\mars & .006 & .004 & .003 & .003 & .004 & .056 \\
\bottomrule
\end{tabular}
\caption{\textbf{Task 1 on 4AA test}, 173 peptide--target pairs, one call per request. Columns as in \cref{tab:notation}. Action minus guided \mars: $+.334$ [$+.297$, $+.373$] in judge acceptance, $+.234$ [$+.200$, $+.269$] in MD-neighbor acceptance.}
\label{tab:task1-4aa}
\end{table}

\begin{table}[h]
\centering
\footnotesize
\setlength{\tabcolsep}{6pt}
\begin{tabular}{@{}lccccc@{}}
\toprule
Target (pairs) & Ours, action & Ours, no action & Ours + guidance & \mars + guidance & \mars \\
\midrule
1 (56) & \best{.456} & .007 & \second{.160} & .134 & .006 \\
2 (59) & \best{.465} & .008 & \second{.177} & .145 & .006 \\
3 (58) & \best{.499} & .008 & \second{.174} & .138 & .006 \\
\bottomrule
\end{tabular}
\caption{\textbf{4AA judge acceptance per target}, the three rarest forecast code combinations of each peptide.}
\label{tab:task1-targets}
\end{table}

\begin{table}[h]
\centering
\footnotesize
\setlength{\tabcolsep}{5pt}
\begin{tabular}{@{}lcccccc@{}}
\toprule
 & Acc.\up & MD\up & Str.$_{90}$\up & Str.$_{95}$\up & Str.$_{99}$\up & Ovl.\down \\
\midrule
\textbf{Ours, action} & \best{.146} & \best{.044} & \best{.035} & \best{.040} & \best{.044} & \best{.043} \\
Ours + guidance & .098 & \second{.036} & .018 & \second{.020} & \second{.023} & \second{.065} \\
\mars + guidance & \second{.108} & .033 & .014 & .017 & .020 & .096 \\
Ours, no action & .091 & .035 & \second{.019} & \second{.020} & \second{.023} & \second{.065} \\
\mars & \second{.108} & .033 & .015 & .018 & .020 & .097 \\
\bottomrule
\end{tabular}
\caption{\textbf{Task 1 on mdCATH test}, 60 domains, 100 requests each, structural success on 56. Columns as in \cref{tab:notation}. Action minus guided \mars in structural success: $+.021$ [$+.007$, $+.037$], $+.023$ [$+.006$, $+.044$] and $+.024$ [$+.006$, $+.046$] at the three percentiles.}
\label{tab:task1-md}
\end{table}

\subsection{Tuned guidance}
\label{sec:tuned}

Tuning the guidance does not close the gap on 4AA, and on mdCATH it reaches the action's structural success only with three times the overlaps.
The guidance of \cref{tab:task1} was fixed on development peptides before any test.
The rule kept the setting with the highest rare-state rate whose clashes stay within one percentage point of unguided sampling.
Tuning for judge acceptance alone drops the clash limit, which is why tuned guidance has more overlaps.

\paragraph{4AA.}
We tuned the guidance strength $s$, the end of its window $u_{\max}$ and the gradient clip $c$ for \mars on 23 development peptides and kept the setting with the highest judge acceptance (\cref{tab:guid-sweep}).
We tuned the guidance weight $w$ of our action in the same way.
On test, tuned guidance reaches .312, below the action's .473 at the paper's $w=1$ ($+.161$ [$+.124$, $+.199$]) and .508 at the tuned $w=3$ ($+.196$ [$+.158$, $+.235$]).
Stronger guidance pushes structures into deep overlaps (.264 of draws, against .024 for the action at either $w$).
Structural success keeps the same order (.324 vs .218, $+.106$ [$+.078$, $+.136$]).

\begin{table}[h]
\centering
\footnotesize
\setlength{\tabcolsep}{2.3pt}
\begin{tabular}{@{}lcccccccccccc@{}}
\toprule
\multicolumn{13}{@{}l}{\emph{4AA, 23 development peptides: \mars + guidance, strength $s$, window $[0,u_{\max}]$, gradient clip $c$}} \\
$s$ & 1 & 2 & 4$^\ast$ & 8 & 16 & 32 & 64 & 4 & \textbf{16} & 4 & 16 \\
$u_{\max}$, $c$ & .8, 1 & .8, 1 & .8, 1 & .8, 1 & .8, 1 & .8, 1 & .8, 1 & 1, 1 & \textbf{1, 1} & .8, 4 & .8, 4 \\
Judge acc. & .019 & .042 & .102 & .187 & .225 & .215 & .205 & .140 & \best{.255} & .208 & \second{.250} \\
\midrule
\multicolumn{13}{@{}l}{\emph{4AA, 23 development peptides: ours, action, guidance weight $w$}} \\
$w$ & 1$^\ast$ & 1.5 & 2 & \textbf{3} \\
Judge acc. & .418 & .435 & \second{.442} & \best{.447} \\
\midrule
\multicolumn{13}{@{}l}{\emph{mdCATH, 24 development domains: \mars + guidance, strength $s$, window $[u_{\min},u_{\max}]$, contact gradients}} \\
$s$ & 0 & 4$^\ast$ & 4 & 16 & 64 & 16 & 64 & \textbf{128} & 256 & 512 & 1024 \\
Window & none & .5--1 & 0--.8 & 0--.8 & 0--.8 & 0--.8 & 0--.8 & \textbf{0--.8} & 0--.8 & 0--.8 & 0--.8 \\
Gradients & none & hard & hard & hard & hard & smooth & smooth & \textbf{smooth} & smooth & smooth & smooth \\
Judge acc. & .081 & .089 & .092 & .117 & .219 & .230 & .374 & \second{.401} & \best{.404} & .322 & .195 \\
C$\alpha$ overlap & .092 & .091 & .092 & .091 & .120 & .118 & .132 & .134 & .135 & .206 & .401 \\
\midrule
\multicolumn{13}{@{}l}{\emph{mdCATH, 24 development domains: ours, action, guidance weight $w$}} \\
$w$ & 1 & 2 & 3$^\ast$ & 5 & 8 & 12 \\
Judge acc. & \best{.148} & .122 & .109 & .090 & .124 & \second{.126} \\
C$\alpha$ overlap & .066 & .061 & .063 & .056 & .061 & .038 \\
\bottomrule
\end{tabular}
\caption{\textbf{Tuning the steering tools} on development proteins (one call per request). Notation as in \cref{sec:baselines}. $^\ast$Setting of \cref{tab:task1}. Bold setting: carried to test. On mdCATH, settings within .005 of the best go to the weaker strength. Stronger guidance raises overlaps.}
\label{tab:guid-sweep}
\end{table}

\paragraph{mdCATH.}
We tuned the guidance strength, its window and hard or smooth contact gradients for \mars on 24 development domains in the same way (\cref{tab:guid-sweep}).
The selected setting uses 32 times the default strength and smooth contact gradients.
For the action, judge acceptance on these domains changes little with $w$ (.09--.15), and the lens's own reading of the requested code rises from .12 at $w=1$ to .23 at $w=12$.
On test, the action with $w=1$ reaches .127 against .146 at the paper's $w=3$.
Tuned guidance reaches the same structural success on test as the action (.042 vs .040, action minus tuned guidance $-.001$ [$-.021$, $+.020$]).
It does so with three times the C$\alpha$ overlaps (.135 vs .043), and its accepted structures leave the target sooner under MD (.31 vs .55 of restarted frames still in the target after 1\,ns, \cref{sec:md-stab}).
Its judge acceptance is higher (.291 vs .146).
The same pattern holds on the other 298 qualifying domains (\cref{sec:more-domains}).

\begin{table}[h]
\centering
\footnotesize
\setlength{\tabcolsep}{5pt}
\begin{tabular}{@{}lcccccc@{}}
\toprule
 & Acc.\up & MD\up & Str.$_{90}$\up & Str.$_{95}$\up & Str.$_{99}$\up & Ovl.\down \\
\midrule
\textbf{Ours, action} & \second{.146} & \second{.044} & \second{.035} & \second{.040} & \second{.044} & \best{.043} \\
\mars + tuned guidance & \best{.291} & \best{.061} & \best{.038} & \best{.042} & \best{.048} & .135 \\
\mars + guidance & .108 & .033 & .014 & .017 & .020 & \second{.096} \\
\bottomrule
\end{tabular}
\caption{\textbf{Tuned guidance on mdCATH test} (60 domains). Structural success: action minus tuned guidance $-.001$ [$-.021$, $+.020$] at the 95th percentile.}
\label{tab:tuned-md}
\end{table}

\subsection{Stability of steered structures under MD}
\label{sec:md-stab}

Under explicit-solvent MD, steered structures from the action stay in the target longer than those from tuned guidance, and on 4AA as long as MD's own target frames.
A structure that lands in a metastable state should stay there under physical dynamics.
We restarted explicit-solvent MD from accepted Task~1 structures and from MD frames of the same target and tracked how often the judge still reads the target (\cref{tab:md-stab}).
On 4AA, each structure is solvated in a TIP3P box with 1.0\,nm padding, minimized and equilibrated for 5\,ps with heavy atoms restrained, and then run freely for 1\,ns at 350\,K.
On mdCATH, each structure is solvated with 0.15\,M NaCl, minimized, equilibrated for 20\,ps at 300\,K and heated over 20\,ps to 450\,K with heavy atoms restrained, and then run freely for 1\,ns at 450\,K.
Every arm uses the same Amber14 force field.
On 4AA, structures from the action stay in the target as long as MD's own target frames do.
Structures from tuned guidance leave much faster, and 40\% of them already drop out during the short restrained preparation.
On mdCATH, structures from the action stay in the target longer than those from tuned guidance at every time.

\begin{table}[h]
\centering
\footnotesize
\setlength{\tabcolsep}{6pt}
\begin{tabular}{@{}lccccccc@{}}
\toprule
 & \multicolumn{5}{c}{4AA, time after restart} & \multicolumn{2}{c}{mdCATH} \\
\cmidrule(lr){2-6}\cmidrule(l){7-8}
Start structures & 0\,ps & 1\,ps & 10\,ps & 100\,ps & 1\,ns & 100\,ps & 1\,ns \\
\midrule
\textcolor{gray}{MD frames in the target} & \textcolor{gray}{.869} & \textcolor{gray}{.794} & \textcolor{gray}{.679} & \textcolor{gray}{.249} & \textcolor{gray}{.045} & \textcolor{gray}{.783} & \textcolor{gray}{.675} \\
\textbf{Ours, action} & \best{.892} & \best{.818} & \best{.704} & \best{.269} & .029 & \best{.670} & \best{.550} \\
\mars + tuned guidance & .594 & .479 & .390 & .177 & .030 & .405 & .311 \\
\bottomrule
\end{tabular}
\caption{\textbf{Share of restarted MD frames still in the target state.} Action minus tuned guidance is better at every time up to 100\,ps on 4AA ($+.30$ to $+.10$) and at both times on mdCATH ($+.26$, $+.21$). Targets are short-lived on 4AA, so every arm is near .03 after 1\,ns.}
\label{tab:md-stab}
\end{table}

\begin{figure}[h]
\centering
\includegraphics[width=\linewidth]{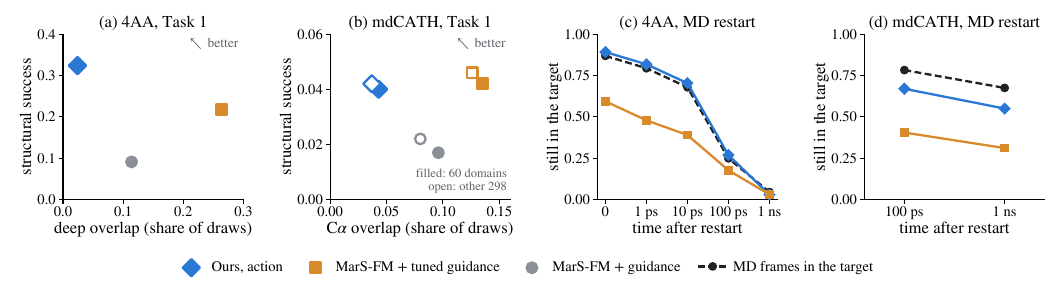}
\caption{\textbf{Steering success and structural quality} (test sets, numbers of \cref{tab:task1-4aa,tab:task1-md,tab:tuned-md,tab:more-domains,tab:md-stab}). (a, b) Structural success at the 95th-percentile cutoff against overlaps (4AA: deep van der Waals clash, mdCATH: C$\alpha$ overlap after relaxation). On mdCATH, filled markers are the 60-domain subset and open markers the other 298 domains. (c, d) Share of restarted explicit-solvent MD frames still in the target. The action reaches the target structurally as often as tuned guidance or more often, with far fewer overlaps, and its structures stay in the target longer under MD.}
\label{fig:tradeoff}
\end{figure}

\Cref{fig:tradeoff} puts the structural success, overlaps and MD retention of the steering tools side by side.

\subsection{All qualifying mdCATH domains}
\label{sec:more-domains}

The results of the 60-domain subset replicate on the other 298 qualifying test domains.
\Cref{tab:more-domains} repeats the mdCATH Task~1 evaluation on these domains with the same targets, requests and scorers.
Against guided \mars, the action improves structural success ($+.020$ [$+.011$, $+.031$]) and judge acceptance ($+.046$ [$+.025$, $+.067$], higher on 137 domains and lower on 103), with half the overlaps.
MD-neighbor acceptance is level ($+.004$ [$-.005$, $+.015$]).
Our generator with guidance and guided \mars are level in structural success ($+.002$ [$-.003$, $+.006$]), so the gain comes from the action.
Over all 358 qualifying domains, the action improves structural success over guided \mars by $+.021$ [$+.013$, $+.030$].
The action reaches the target 1.6$\times$ as often as the same generator without it ($+.055$ [$+.035$, $+.075$], higher on 148 domains and lower on 95), nearly doubles structural success ($+.019$ [$+.011$, $+.029$]) and has fewer overlaps.
Tuned guidance again has higher judge acceptance at the same structural success ($-.004$ [$-.013$, $+.006$]) and with 3.4$\times$ the overlaps.

\begin{table}[h]
\centering
\footnotesize
\setlength{\tabcolsep}{6pt}
\begin{tabular}{@{}lcccccc@{}}
\toprule
 & Acc.\up & MD\up & Str.$_{90}$\up & Str.$_{95}$\up & Str.$_{99}$\up & Ovl.\down \\
\midrule
\textbf{Ours, action} & \second{.148} & \second{.046} & \second{.040} & \second{.042} & \second{.044} & \best{.037} \\
Ours + guidance & .099 & .040 & .020 & .023 & .026 & \second{.053} \\
\mars + guidance & .103 & .042 & .020 & .022 & .025 & .080 \\
Ours, no action & .094 & .040 & .020 & .023 & .025 & .057 \\
\mars + tuned guidance & \best{.259} & \best{.070} & \best{.041} & \best{.046} & \best{.054} & .126 \\
\bottomrule
\end{tabular}
\caption{\textbf{Task 1 on the remaining 298 qualifying mdCATH test domains}, 32 requests per domain and arm, one call each. Structural success on 288 domains, because 10 targets occur in a single replica. Guidance arms without ``tuned'' use the settings of \cref{tab:task1}.}
\label{tab:more-domains}
\end{table}

\section{Task 2: natural simulation on a physical clock}
\label{sec:task2-app}

\subsection{Rollouts and full official table}
\label{sec:task2-full}

\method is closer to MD than \mars{}+R (relaxation inside the tree) in SS, MSM states, $\Delta G$ error and C$\alpha$ overlaps, and no metric is significantly worse (\cref{tab:task2-full}).
Each mdCATH test domain gets two groups of 50 trajectories from the start structure.
In the first group the first call has a 50\,ns lag and the next four calls 100\,ns, reaching 450\,ns.
In the second group all five calls have a 100\,ns lag, reaching 500\,ns.
Together they give 50 frames at every 50\,ns from 50 to 500\,ns and 500 frames per domain, the ensemble size of \mars.
\Cref{tab:task2-full} adds \mars with relaxation after sampling and the intervals of the main comparisons to \cref{tab:task2}.

\begin{table}[h]
\centering
\footnotesize
\setlength{\tabcolsep}{2.5pt}
\begin{tabular}{@{}lcccccccccc@{}}
\toprule
 & Diversity & Global & Per-target & RMSF & $R_g$ & SS & MSM & $\Delta G$ & $\Delta G$ & CA \\
 & $r$ \up & RMSF $r$ \up & RMSF $r$ \up & JSD \down & JSD \down & JSD \down & JSD \down & MAE \down & $r$ \up & overlap \down \\
\midrule
\textcolor{gray}{MD (oracle)} & \textcolor{gray}{.822} & \textcolor{gray}{.825} & \textcolor{gray}{.896} & \textcolor{gray}{.185} & \textcolor{gray}{.073} & \textcolor{gray}{.072} & \textcolor{gray}{.192} & \textcolor{gray}{0.892} & \textcolor{gray}{.896} & \textcolor{gray}{.000} \\
\midrule
\mars & \second{.656} & \best{.715} & .887 & .257 & .100 & .132 & .189 & 1.064 & .858 & .899 \\
\mars + R, after sampling & \second{.656} & \second{.713} & .887 & \best{.253} & \second{.086} & .145 & .186 & 1.168 & \second{.861} & .113 \\
\mars + R, inside the tree & .653 & .712 & .887 & \second{.254} & .088 & .142 & .181 & 1.174 & \second{.861} & .102 \\
Hybrid + R & .634 & .694 & .834 & .330 & .108 & \best{.121} & .235 & \best{1.034} & \second{.861} & .095 \\
MDGen-20 chain & .300 & .341 & .411 & .506 & .207 & .257 & .441 & 1.370 & .821 & .859 \\
\midrule
\method, action off & .605 & .650 & \second{.892} & .271 & \best{.081} & .150 & \best{.155} & 1.290 & \best{.871} & \second{.092} \\
\textbf{\method} & \best{.677} & .704 & \best{.895} & .271 & .088 & \second{.123} & \second{.158} & \second{1.053} & .843 & \best{.066} \\
\midrule
\multicolumn{11}{@{}l}{\emph{Paired differences, 95\% intervals}} \\
\method $-$ \mars{}+R (tree) & $+$.024 & $-$.007 & $+$.008 & $+$.017 & $+$.001 & $\mathbf{-.020}$ & $\mathbf{-.023}$ & $\mathbf{-.120}$ & $-$.018 & $\mathbf{-.036}$ \\
 & {\tiny[$-$.023, $+$.071]} & {\tiny[$-$.035, $+$.019]} & {\tiny[$-$.005, $+$.021]} & {\tiny[$-$.002, $+$.035]} & {\tiny[$-$.004, $+$.005]} & {\tiny[$-$.030, $-$.009]} & {\tiny[$-$.035, $-$.010]} & {\tiny[$-$.207, $-$.027]} & {\tiny[$-$.036, $+$.001]} & {\tiny[$-$.041, $-$.032]} \\
\method $-$ action off & $\mathbf{+.072}$ & $\mathbf{+.054}$ & $+$.003 & $+$.001 & $+$.007 & $\mathbf{-.027}$ & $+$.003 & $\mathbf{-.236}$ & $-$.028 & $\mathbf{-.026}$ \\
 & {\tiny[$+$.018, $+$.128]} & {\tiny[$+$.023, $+$.086]} & {\tiny[$-$.011, $+$.012]} & {\tiny[$-$.018, $+$.019]} & {\tiny[$+$.002, $+$.011]} & {\tiny[$-$.035, $-$.019]} & {\tiny[$-$.008, $+$.014]} & {\tiny[$-$.327, $-$.147]} & {\tiny[$-$.047, $-$.009]} & {\tiny[$-$.029, $-$.023]} \\
\bottomrule
\end{tabular}
\caption{\textbf{Task 2 on mdCATH test, all arms} (495 domains). Bold differences favor \method with intervals excluding zero.}
\label{tab:task2-full}
\end{table}

\subsection{Protein topologies unseen in training}
\label{sec:cath}

\method keeps its accuracy on protein folds unseen in training, where its advantage over \mars{}+R is largest.
We split the test domains by whether their CATH topology (class, architecture, topology) occurs among the training domains (CATH v4.2.0, the release mdCATH was built from).
55 test domains in 49 topologies have no training domain of the same topology.
On these domains \method is closer to MD than \mars{}+R on 8 of the 10 metrics and worse on none (\cref{tab:cath}).
Its $\Delta G$ error is .96 against 1.67, and its SS JSD is .132 against .192.
\method is about as accurate on these folds as on seen ones, while \mars{}+R loses accuracy in SS and $\Delta G$ (SS JSD .136 to .192, $\Delta G$ error 1.11 to 1.67).
On seen topologies \method stays closer to MD in SS, MSM states and C$\alpha$ overlaps.
The action's gain on the clock holds in both groups ($S(t)$ error .037 vs .094 for action off on seen and .054 vs .123 on unseen topologies).

\begin{table}[h]
\centering
\footnotesize
\setlength{\tabcolsep}{3.4pt}
\begin{tabular}{@{}lcccccccccc@{}}
\toprule
 & Diversity & Global & Per-target & RMSF & $R_g$ & SS & MSM & $\Delta G$ & $\Delta G$ & CA \\
 & $r$ \up & RMSF $r$ \up & RMSF $r$ \up & JSD \down & JSD \down & JSD \down & JSD \down & MAE \down & $r$ \up & overlap \down \\
\midrule
\multicolumn{11}{@{}l}{\emph{Unseen topologies (55 domains)}} \\
\quad \mars + R & .758 & .779 & .869 & .253 & .097 & .192 & .177 & 1.669 & .880 & .113 \\
\quad \textbf{\method} & \best{.856} & \best{.842} & \best{.890} & \best{.232} & \best{.078} & \best{.132} & \best{.133} & \best{0.957} & \best{.922} & \best{.083} \\
\quad Difference & $\mathbf{+.097}$ & $\mathbf{+.063}$ & $+$.021 & $-$.021 & $\mathbf{-.019}$ & $\mathbf{-.060}$ & $\mathbf{-.045}$ & $\mathbf{-.712}$ & $\mathbf{+.042}$ & $\mathbf{-.030}$ \\
\midrule
\multicolumn{11}{@{}l}{\emph{Seen topologies (440 domains)}} \\
\quad \mars + R & .648 & \best{.711} & .889 & \best{.255} & \best{.086} & .136 & .182 & 1.112 & \best{.863} & .101 \\
\quad \textbf{\method} & \best{.653} & .687 & \best{.895} & .276 & .089 & \best{.121} & \best{.161} & \best{1.065} & .834 & \best{.064} \\
\quad Difference & $+$.005 & $-$.024 & $+$.006 & $+$.022 & $+$.003 & $\mathbf{-.015}$ & $\mathbf{-.021}$ & $-$.046 & $-$.029 & $\mathbf{-.037}$ \\
\bottomrule
\end{tabular}
\caption{\textbf{Task 2 by CATH topology} (\mars{}+R: relaxation inside the tree). Bold differences favor \method with 95\% intervals excluding zero. On seen topologies RMSF JSD ($+.022$) and $\Delta G$ $r$ ($-.029$) favor \mars{}+R.}
\label{tab:cath}
\end{table}

\subsection{Code and SS condition}
\label{sec:cond-abl}

The two parts of the mdCATH action work together. With both, the $S(t)$ error falls from .097 to .037, while neither alone keeps the clock better than action off.
On mdCATH the action has two parts, the code and the SS condition (\cref{eq:ss-condition}).
\Cref{tab:cond-abl} separates them with the same domains, lags, relaxation and sampling.
\emph{Code only} leaves the SS condition empty.
\emph{SS only} needs a model that accepts an empty code, so we trained one with the same recipe, the code always dropped.
Replacing the lens codes by the 12 zero-shot $k$-means states of \cref{tab:lens}, with a world model trained the same way on those codes, gives the same clock ($S(t)$ error .038) but worse $R_g$ JSD (.108 vs .088), MSM JSD (.198 vs .158) and C$\alpha$ overlap (.081 vs .066).
A pipeline without any lens, made of the $k$-means world model, a policy that reads only the 13 collective features of \cref{tab:lens-hp} and an SS regressor fitted to those features, still beats action off on the clock (.061 vs .097).

\begin{table}[h]
\centering
\footnotesize
\setlength{\tabcolsep}{3.6pt}
\begin{tabular}{@{}lccccccccc@{}}
\toprule
 & $S(t)$ & Unfold & \multicolumn{2}{c}{Drift} & $R_g$ & SS & MSM & $\Delta G$ & CA \\
\cmidrule(lr){4-5}
Action & err.\down & err.\down & $Q$ & SS & JSD\down & JSD\down & JSD\down & MAE\down & overlap\down \\
\midrule
Off & .097 & .241 & $+$.037 & $+$.051 & \best{.081} & .150 & \best{.155} & 1.290 & .092 \\
Code only & .080 & .239 & $-$.018 & \best{$+$.004} & .096 & .143 & .181 & 1.093 & \best{.055} \\
SS condition only & .105 & .253 & $-$.042 & $-$.032 & \second{.087} & .159 & .179 & 2.120 & .091 \\
\textbf{Code + SS condition (ours)} & \best{.037} & \second{.216} & \second{$-$.008} & \second{$+$.013} & .088 & \second{.123} & \second{.158} & \second{1.053} & \second{.066} \\
$k$-means codes + SS condition & \second{.038} & \best{.211} & \best{$-$.006} & $+$.021 & .108 & \best{.116} & .198 & \best{1.032} & .081 \\
No lens anywhere & .061 & .222 & $+$.012 & $+$.037 & .108 & .146 & .187 & 1.093 & .095 \\
\bottomrule
\end{tabular}
\caption{\textbf{Parts of the mdCATH action} (495 test domains). Drift: change of the per-domain $Q$ and SS errors from the first to the last 100\,ns (closer to 0 is better). Code + SS minus code only: $S(t)$ error $-.043$ [$-.058$, $-.017$]. Code + SS minus SS only: $-.069$ [$-.086$, $-.045$]. Code only minus off: $-.018$ [$-.054$, $+.016$].}
\label{tab:cond-abl}
\end{table}

\subsection{Guidance weight}
\label{sec:w}

Every guidance weight $w$ from 1 to 3 outperforms \mars{}+R (better on 3--5 metrics, worse on none).
\Cref{tab:w} varies $w$ in the rollouts.
At $w=1$ the rollouts are also closer to MD than action off on six of the official metrics and worse on none (\cref{tab:task2-full}).
Smaller $w$ improves the ensemble shape, and $w\ge3$ keeps the $S(t)$ error lowest.
The paper's $w=3$ was fixed on development domains, where it reduced the late loss of secondary structure.
On 4AA, the paper's $w=1$ gives the best backbone torsions, and larger $w$ leaves the slow-coordinate metrics unchanged.

\begin{table}[h]
\centering
\footnotesize
\setlength{\tabcolsep}{3.2pt}
\begin{tabular}{@{}lcccccccccccc@{}}
\toprule
 & Diversity & Global & Per-target & RMSF & $R_g$ & SS & MSM & $\Delta G$ & $\Delta G$ & CA & $S(t)$ \\
 & $r$ \up & RMSF $r$ \up & RMSF $r$ \up & JSD \down & JSD \down & JSD \down & JSD \down & MAE \down & $r$ \up & overlap \down & err.\down \\
\midrule
$w=1$ & \second{.682} & \second{.713} & \best{.900} & \best{.237} & \best{.076} & \second{.121} & .166 & 1.110 & \best{.871} & .080 & .053 \\
$w=2$ & \best{.685} & \best{.716} & \second{.898} & \second{.250} & \second{.081} & \best{.118} & \second{.164} & \second{1.058} & .856 & .071 & \second{.040} \\
\textbf{$w=3$ (paper)} & .677 & .704 & .895 & .271 & .088 & .123 & \best{.158} & \best{1.053} & .843 & \second{.066} & \best{.037} \\
$w=5$ & .671 & .690 & .879 & .304 & .106 & .136 & .166 & 1.074 & .827 & \best{.064} & \best{.037} \\
\midrule
\mars + R & .653 & .712 & .887 & .254 & .088 & .142 & .181 & 1.174 & \second{.861} & .102 & n/a \\
\bottomrule
\end{tabular}
\caption{\textbf{Guidance weight of the rollouts} (mdCATH test, 495 domains).}
\label{tab:w}
\end{table}

\subsection{Comparison with PLaTITO}
\label{sec:platito}

On the 73 test domains outside PLaTITO's training MD, \method is closer to MD on five of the seven official metrics that can be computed from C$\alpha$ atoms alone and worse on none, and follows MD's unfolding far more closely (\cref{tab:platito}).
PLaTITO also generates at a physical lag, and 72 of these 73 domains are longer than the proteins it was trained on.

\begin{table}[h]
\centering
\footnotesize
\setlength{\tabcolsep}{4pt}
\begin{tabular}{@{}lcccccccccc@{}}
\toprule
 & Diversity & Global & Per-target & RMSF & $R_g$ & $\Delta G$ & $\Delta G$ & $S(t)$ & Unfold & RMSD \\
 & $r$ \up & RMSF $r$ \up & RMSF $r$ \up & JSD \down & JSD \down & MAE \down & $r$ \up & err.\down & err.\down & err.\down \\
\midrule
\mars & \second{.505} & \best{.625} & \second{.795} & .316 & \second{.112} & 1.390 & \best{.757} & n/a & n/a & n/a \\
PLaTITO & .140 & .379 & .696 & .395 & .143 & 1.942 & .644 & .236 & .535 & 6.05 \\
\method, action off & .451 & .542 & .753 & \second{.307} & \best{.104} & \second{1.132} & \second{.702} & \second{.066} & \second{.195} & \best{3.30} \\
\textbf{\method} & \best{.634} & \second{.618} & \best{.805} & \best{.301} & .113 & \best{1.003} & .656 & \best{.060} & \best{.186} & \second{4.05} \\
\bottomrule
\end{tabular}
\caption{\textbf{PLaTITO comparison} on the 73 mdCATH test domains outside PLaTITO's training data (C$\alpha$-only metrics). RMSD err.: C$\alpha$-RMSD to the start against MD (\AA). \method minus PLaTITO is better on diversity, both RMSF correlations, RMSF JSD and $\Delta G$ MAE.}
\label{tab:platito}
\end{table}

\subsection{The physical clock}
\label{sec:clock-app}

A single call keeps the physical clock. With the action, one 100\,ns call and two 50\,ns calls reach the same mean native-contact fraction and unfolded share, and from MD frames that have left the start, one call changes $Q$ within .01--.02 of MD at every lag.

\paragraph{One call or two.}
From MD frames at 50--300\,ns of the test domains, we generated 100\,ns ahead with one call or with two calls of 50\,ns (\cref{tab:route}).
With the action both routes reach the same mean native-contact fraction and unfolded share, while without it two calls unfold further.
We also ask how well the 50\,ns transitions between lens codes, applied twice, predict the 100\,ns transitions observed in MD (a Chapman--Kolmogorov score, 1 is perfect).
This score is .72 with the action, against .67 without it and .77--.78 for MD itself.

\begin{table}[h]
\centering
\footnotesize
\setlength{\tabcolsep}{6pt}
\begin{tabular}{@{}lcccccc@{}}
\toprule
 & \multicolumn{3}{c}{Action off} & \multicolumn{3}{c}{\method} \\
\cmidrule(lr){2-4}\cmidrule(l){5-7}
After 100\,ns & 1$\times$100\,ns & 2$\times$50\,ns & MD & 1$\times$100\,ns & 2$\times$50\,ns & MD \\
\midrule
Mean $Q$ & .332 & .294 & .363 & .332 & .331 & .356 \\
Helix-and-strand fraction & .204 & .182 & .259 & .203 & .212 & .255 \\
Unfolded share & .780 & .852 & .711 & .760 & .768 & .725 \\
$Q$ CRPS\down & .059 & .076 & n/a & .057 & .060 & n/a \\
\bottomrule
\end{tabular}
\caption{\textbf{One 100\,ns call or two 50\,ns calls}, from MD frames of 494 (action off) and 476 (\method) test domains. Unfolded share: draws whose $Q$ is below the domain's still-native threshold.}
\label{tab:route}
\end{table}

\begin{figure}[h]
\centering
\includegraphics[width=.8\linewidth]{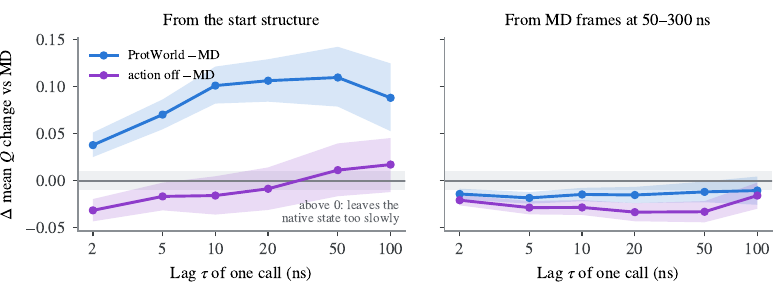}
\caption{\textbf{One call at many lags} (127 mdCATH test domains, 4 draws per source, no relaxation). Difference between the model's and MD's mean change of $Q$ over one call. Grey band: $\pm.01$. Shaded: 95\% intervals.}
\label{fig:lag-clock}
\end{figure}

\paragraph{Fine lags.}
\Cref{fig:lag-clock} asks whether a single call has the right clock at lags from 2 to 100\,ns.
From MD frames that have already left the start, \method changes $Q$ within .01--.02 of MD at every lag, closer than action off.
Pooled over all sources, it matches MD at 2, 5, 50 and 100\,ns.
From the folded start it leaves the native state too slowly at every lag, the early delay of \cref{fig:clock}, so the delay does not come from the long lag of a call.

\begin{figure}[h]
\centering
\includegraphics[width=.5\linewidth]{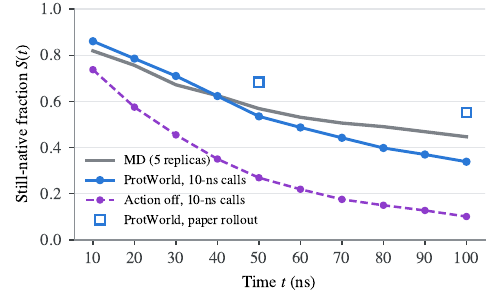}
\caption{\textbf{Rollouts with 10\,ns calls} (64 mdCATH test domains, relaxation after every call). Squares: the paper's rollout at 50 and 100\,ns on the same domains.}
\label{fig:fine-rollout}
\end{figure}

\paragraph{Shorter calls.}
\Cref{fig:fine-rollout} rolls out 64 test domains with ten calls of 10\,ns (16 trajectories per domain).
The action halves the per-domain $S(t)$ error over 10--100\,ns (.139 vs .274 without it, $-.136$ [$-.183$, $-.089$]).
With 10\,ns calls the early delay disappears. The still-native fraction stays within the 95\% interval of MD from 20 to 70\,ns and falls below MD from 80\,ns (.34 vs .45 at 100\,ns).

\begin{figure}[h]
\centering
\includegraphics[width=\linewidth]{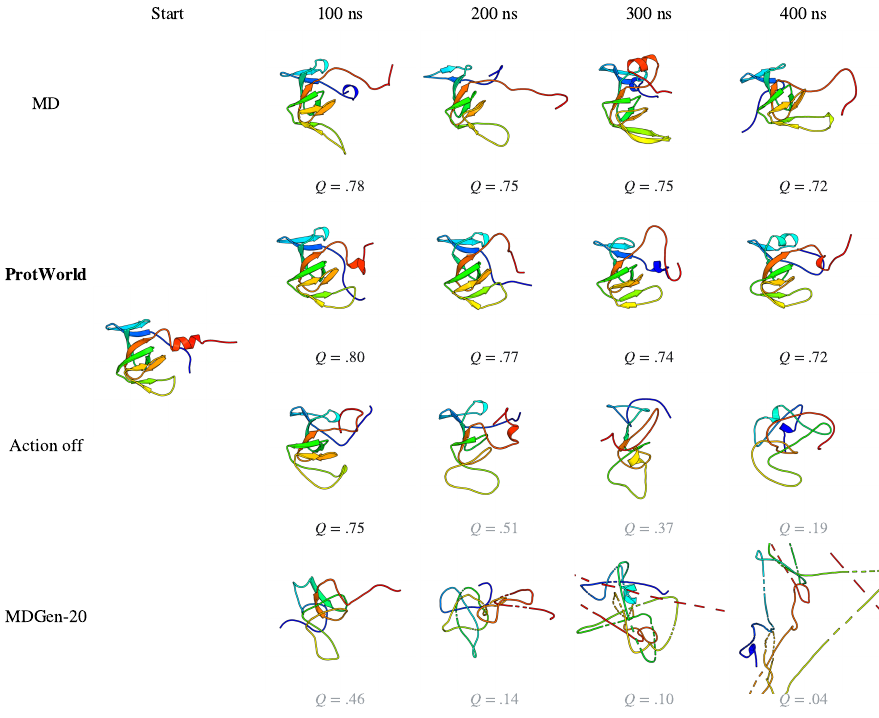}
\caption{\textbf{A rollout on 2hc8A00}, a domain that MD keeps folded (mdCATH test, selected for clarity). Rows: one MD replica and one trajectory of each model with 100\,ns calls, each the one whose $Q$ is closest to the median of its model (MDGen-20 has one chained trajectory). Under each frame: the native-contact fraction $Q$, grey when below the domain's still-native threshold (.64). Dashed lines: chain breaks. Frames are superposed on the start and colored from the N-terminus (blue) to the C-terminus (red).}
\label{fig:roll-keep}
\end{figure}

\begin{figure}[h]
\centering
\includegraphics[width=\linewidth]{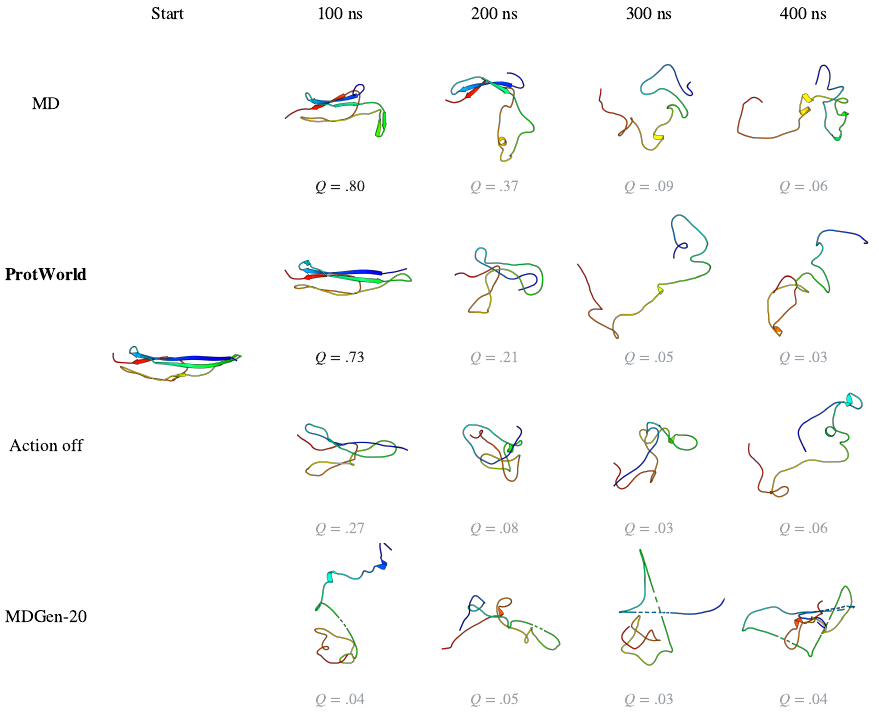}
\caption{\textbf{A rollout on 3nz3A00}, a domain that MD unfolds between 100 and 200\,ns. As \cref{fig:roll-keep}, with a still-native threshold of .57.}
\label{fig:roll-unfold}
\end{figure}

\paragraph{Example rollouts.}
\Cref{fig:roll-keep,fig:roll-unfold} follow one trajectory of each model on two test domains.
Each row is the trajectory whose $Q$ over 100--400\,ns is closest to the median of its model, so the rows show typical rather than best cases.
On 2hc8A00, MD keeps the fold to 400\,ns.
\method keeps it as well. Without the action the fold is lost after 100\,ns, and MDGen-20 loses it within 100\,ns.
Over all trajectories, 37 of the 50 of \method are native at every time shown, as are 4 of the 5 MD replicas and none without the action.
On 3nz3A00, MD leaves the native state between 100 and 200\,ns.
\method leaves it in the same interval, and without the action it is left before 100\,ns.

\subsection{Forecasting from MD frames}
\label{sec:forecast-app}

\begin{figure}[h]
\centering
\includegraphics[width=.6\linewidth]{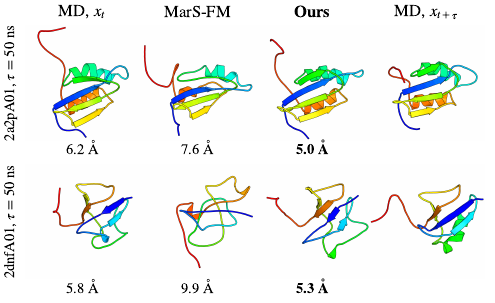}
\caption{\textbf{More forecasts from an MD frame} (mdCATH test, selected for clarity as in \cref{fig:forecast}). The closest of four draws to the MD frame $x_{t+\tau}$, with its C$\alpha$-RMSD to $x_{t+\tau}$ (under $x_t$: the MD change).}
\label{fig:forecast-more}
\end{figure}

Forecasts from MD frames beat \mars at every lead tested and a chained MDGen-20 at 50 and 100\,ns.
\Cref{tab:forecast} gives the forecast scores behind \cref{fig:forecast}, and the action-off model against more references over sources every 20\,ns.
At 10\,ns, inside MDGen-20's own 20\,ns window, the two are close.
Copying the input frame keeps the judge state more often, because lens states are metastable, but is far worse in CRPS.
\Cref{fig:forecast-more} shows two more examples.

\begin{table}[h]
\centering
\footnotesize
\setlength{\tabcolsep}{4.5pt}
\begin{tabular}{@{}lccccccccc@{}}
\toprule
\multicolumn{10}{@{}l}{\emph{One call with the action, sources at 100, 200 and 300\,ns (476 domains), $\tau=50$\,ns}} \\
 & \multicolumn{3}{c}{$Q$ CRPS\down} & \multicolumn{3}{c}{SS CRPS\down} & \multicolumn{3}{c}{Judge hit\up} \\
\midrule
\textbf{\method} & \multicolumn{3}{c}{\best{.048}} & \multicolumn{3}{c}{\best{.051}} & \multicolumn{3}{c}{\best{.47}} \\
\method, action off & \multicolumn{3}{c}{\second{.050}} & \multicolumn{3}{c}{\second{.055}} & \multicolumn{3}{c}{\second{.44}} \\
\mars & \multicolumn{3}{c}{.067} & \multicolumn{3}{c}{.068} & \multicolumn{3}{c}{.36} \\
\midrule
\multicolumn{10}{@{}l}{\emph{Action off, sources every 20\,ns from 20 to 300\,ns (494 domains)}} \\
Lead $\tau$ & 10 & 50 & 100 & 10 & 50 & 100 & 10 & 50 & 100 \\
\midrule
\method, action off & \second{.040} & \best{.053} & \best{.059} & \best{.047} & \best{.056} & \best{.058} & .547 & \second{.426} & \second{.388} \\
\mars & .086 & \second{.071} & \second{.067} & .080 & \second{.070} & \second{.064} & .310 & .335 & .342 \\
MDGen-20 chain & \best{.039} & .081 & .127 & \second{.051} & .081 & .105 & \second{.572} & .348 & .292 \\
Copy of the input frame & .044 & .079 & .109 & .059 & .075 & .089 & \best{.652} & \best{.485} & \best{.405} \\
\bottomrule
\end{tabular}
\caption{\textbf{Forecasts from MD frames} (mdCATH test, four draws per source). Judge hit: share of draws whose judge code equals that of the MD frame $\tau$ later. The two blocks use different source frames, so values are compared only within a block.}
\label{tab:forecast}
\end{table}

\subsection{Physical validity}
\label{sec:validity}

Among the generators, \method has the fewest chain breaks, C$\alpha$ overlaps and heavy-atom clashes.
\Cref{tab:validity} checks 100 random frames per domain and arm for these three structural defects.

\begin{table}[h]
\centering
\footnotesize
\setlength{\tabcolsep}{6pt}
\begin{tabular}{@{}lccc@{}}
\toprule
 & Chain break\down & C$\alpha$ overlap\down & Heavy-atom clash\down \\
\midrule
\textcolor{gray}{MD} & \textcolor{gray}{.000} & \textcolor{gray}{.000} & \textcolor{gray}{.000} \\
\midrule
\mars & .245 & .897 & 1.000 \\
\mars + R, inside the tree & .196 & .101 & .125 \\
Hybrid + R & .194 & .095 & .121 \\
MDGen-20 chain & .755 & .858 & 1.000 \\
\method, action off & \second{.187} & \second{.093} & \second{.118} \\
\textbf{\method} & \best{.149} & \best{.066} & \best{.105} \\
\bottomrule
\end{tabular}
\caption{\textbf{Share of frames with a structural defect} (mdCATH test, 495 domains, 100 frames each). Chain break: neighboring C$\alpha$ atoms more than 4.4\,\AA\ apart. Clash: non-bonded heavy atoms separated by at least three bonds and closer than 2.2\,\AA. \method minus \mars{}+R: $-.047$, $-.035$ and $-.021$, all better.}
\label{tab:validity}
\end{table}

\paragraph{Rollout frames under MD.}
We restarted explicit-solvent MD at 450\,K for 1\,ns from rollout frames at 100 and 400\,ns, from MD frames at the same times, and from \mars{}+R samples, two frames per domain and arm for 64 test domains (\cref{tab:md-restart}).
Preparation and force field are those of \cref{sec:md-stab}.
All runs from rollout frames finished.
They move away from their start less than \mars{}+R samples over the first 100\,ps, and lose no more native contacts.
Like every generated structure, they relax more than MD's own frames in the first nanosecond.

\begin{table}[h]
\centering
\footnotesize
\setlength{\tabcolsep}{6pt}
\begin{tabular}{@{}lcccccc@{}}
\toprule
 & \multicolumn{3}{c}{C$\alpha$-RMSD to the restart (\AA)\down} & $|\Delta Q|$\down & $|\Delta\mathrm{SS}|$\down & Failed \\
\cmidrule(lr){2-4}
Start structures & 10\,ps & 100\,ps & 1\,ns & at 1\,ns & at 1\,ns & runs\down \\
\midrule
\textcolor{gray}{MD frames} & \textcolor{gray}{1.46} & \textcolor{gray}{2.97} & \textcolor{gray}{5.62} & \textcolor{gray}{.030} & \textcolor{gray}{.049} & \textcolor{gray}{0} \\
\textbf{\method rollout frames} & \best{2.00} & \best{3.89} & \best{7.07} & \best{.051} & \best{.060} & \best{0} \\
\mars + R & 2.20 & 4.25 & 7.58 & .053 & .068 & 1 \\
\bottomrule
\end{tabular}
\caption{\textbf{MD restarted from Task 2 frames} (64 mdCATH test domains, 128 runs per arm). \method minus \mars{}+R in C$\alpha$-RMSD: $-.20$ [$-.28$, $-.12$] at 10\,ps and $-.36$ [$-.59$, $-.14$] at 100\,ps (better), $-.51$ [$-1.09$, $+.09$] at 1\,ns.}
\label{tab:md-restart}
\end{table}

\subsection{4AA}
\label{sec:4aa-app}

On 4AA, \method rollouts are closer to MD than \mars rollouts on all four slow-coordinate metrics and have fewer clashes (.15\% vs .99\% of frames below 1.5\,\AA, 2.86\% vs 5.67\% with a deep overlap), at a higher backbone-torsion distance.
\Cref{tab:4aa} gives the 4AA Task~2 metrics of \cref{sec:exp-task2}.
The four slow-coordinate metrics are the Jensen--Shannon distances of the first TICA coordinate, the joint first two TICA coordinates and the MSM state populations, and the error of macrostate populations.
MDGen with its public 4AA weights, scored on all its 10-ps frames, is as accurate as the \mars paper reports for it.
Its backbone torsions lie between those of \mars and \method, but it is further from MD than \method on all four slow-coordinate metrics, with five times the clashes.
In kinetics, the 2\,ns transitions between macrostates are closer to MD than two halves of the same MD trajectory are to each other (JSD .23 vs .39).
The slowest implied timescale is 2.8--2.9\,ns against 4.1\,ns in MD, and the autocorrelation of the slowest TICA coordinate at 2\,ns is closest to MD for \method (.73 of MD's, against .51 for \mars rollouts).
Scored on one chain per peptide, the format of MDGen's output, it is also closer than MDGen and \mars.

\begin{table}[h]
\centering
\footnotesize
\setlength{\tabcolsep}{4.5pt}
\begin{tabular}{@{}lcccccccc@{}}
\toprule
 & \multicolumn{2}{c}{Torsion JSD\down} & \multicolumn{4}{c}{Slow coordinates\down} & \multicolumn{2}{c}{Clashes\down} \\
\cmidrule(lr){2-3}\cmidrule(lr){4-7}\cmidrule(l){8-9}
 & Backbone & Side chain & TICA-0 & TICA-0,1 & MSM & Macrostate & Any & Deep \\
\midrule
\mars rollout & \second{.088} & \best{.074} & .200 & .281 & .197 & .570 & .99\% & 5.67\% \\
\mars tree & \best{.085} & \second{.075} & .200 & .279 & .200 & .592 & .93\% & 5.37\% \\
MDGen$^\dagger$ & .094 & .078 & .213 & .301 & .231 & .991 & .75\% & 4.30\% \\
\method, action off & .100 & .076 & \best{.178} & \best{.265} & \best{.177} & \best{.519} & \best{.12\%} & \best{2.84\%} \\
\textbf{\method} & .102 & .078 & \best{.178} & \second{.266} & \second{.180} & \second{.530} & \second{.15\%} & \second{2.86\%} \\
\bottomrule
\end{tabular}
\caption{\textbf{Task 2 on 4AA test-100} (2\,ns per call). Macrostate: error of the MSM macrostate populations. Clashes: frames with a non-bonded heavy-atom pair closer than 1.5\,\AA\ (any) or than the sum of van der Waals radii minus 1\,\AA\ (deep). $^\dagger$Public weights, one 100\,ns trajectory per peptide from the same start, as in its repository, scored on all 10,000 frames at 10\,ps. Our arms and \mars have 200 chains of 50 frames at 2\,ns (10,000 frames) per peptide.}
\label{tab:4aa}
\end{table}